\documentclass{article}
\usepackage{xspace}

\usepackage{microtype}
\usepackage{graphicx}
\usepackage{subcaption}
\usepackage{booktabs} 
\usepackage{amsmath}

\usepackage{hyperref}

\newcommand{\x}{\mathbf{x}}
\newcommand{\Q}{\mathbf{Q}}
\newcommand{\bmu}{\boldsymbol{\mu}}
\usepackage{longtable}

\usepackage{xurl}
\usepackage{placeins}

\usepackage[preprint]{icml2026}

\usepackage{amsmath}
\usepackage{amssymb}
\usepackage{mathtools}
\usepackage{amsthm}

\usepackage[capitalize,noabbrev]{cleveref}

\theoremstyle{plain}

\theoremstyle{definition}

\theoremstyle{remark}

\usepackage[textsize=tiny]{todonotes}

\icmltitlerunning{TransLatent}

\newcommand{\tool}{\textsc{TransLatent}\xspace}

\icmltitlerunning{TransLatent}

\begin{document}

\twocolumn[
  \icmltitle{\tool{}: A Unified Coordinate Frame for the Shared Geometry of Residual Layer Activations in Language Models}

  \icmlsetsymbol{equal}{*}

\begin{icmlauthorlist}
  \icmlauthor{Alexander D. Greenhalgh}{gt}
  \icmlauthor{Mansi Phute}{gt}
  \icmlauthor{Aeree Cho}{gt}
  \icmlauthor{Matthew Hull}{gt}
  \icmlauthor{Alec Helbling}{gt}
  \icmlauthor{ShengYun Peng}{gt}
  \icmlauthor{Duen Horng (Polo) Chau}{gt}
\end{icmlauthorlist}

\icmlaffiliation{gt}{Georgia Institute of Technology, Atlanta, GA, USA}

\icmlcorrespondingauthor{Alexander D. Greenhalgh}{agreenhalgh3@gatech.edu}

  \icmlkeywords{Machine Learning, ICML}

\vskip 0.2in
]

\printAffiliationsAndNotice{}

\begin{abstract}
Do independently trained language models learn a common internal representation of language? Large language models are widely hypothesized to learn a shared geometry of text, and we discover that this property holds for their residual streams. We introduce \tool{}: the first unified coordinate frame for the residual streams of independently trained language models that supports next-token prediction, generalizing across 20 models from 10 families (135M--72B parameters and stream widths of 576--8{,}192). \tool{} builds a shared coordinate system by fitting $M$ orthogonal maps from normalized token and passage states, compared with $M(M-1)$ maps when each directed pair is fitted independently. We fit the frame on six core models and attach 14 held-out models with one map each.
The frame supports next-token prediction from a single model's \emph{translated} states or the \emph{pooled} states of multiple models. On held-out documents, pooling five source models into the mid-depth residual state of another model recovers 93.5\% of the next-token loss gap to the mean-state baseline against 92.4\% for a linear model stitch optimized directly on the loss. Single-source recovery averages 89.9\% across 30 core pairs and 89.7\% for held-out models. In a 512-feature sparse autoencoder (SAE) trained on passage states, 478 of 507 active features are shared across all 15 core pairs ($r \geq 0.7$), with 84.9\% mean feature agreement across the 14 held-out models. The \tool{} frame enables cross-model steering at 97\% of the within-model score for \emph{supervised} vectors and 120\% for \emph{unsupervised} vectors learned from pooled passage states. We open-source our code at \href{https://github.com/poloclub/TransLatent}{TransLatent} and release the \tool{} \href{https://pypi.org/project/translatent/0.1.0/}{Python package} for residual stream translation.
\end{abstract}

\begin{figure*}[!t]
  \centering
  \includegraphics[width=\textwidth]{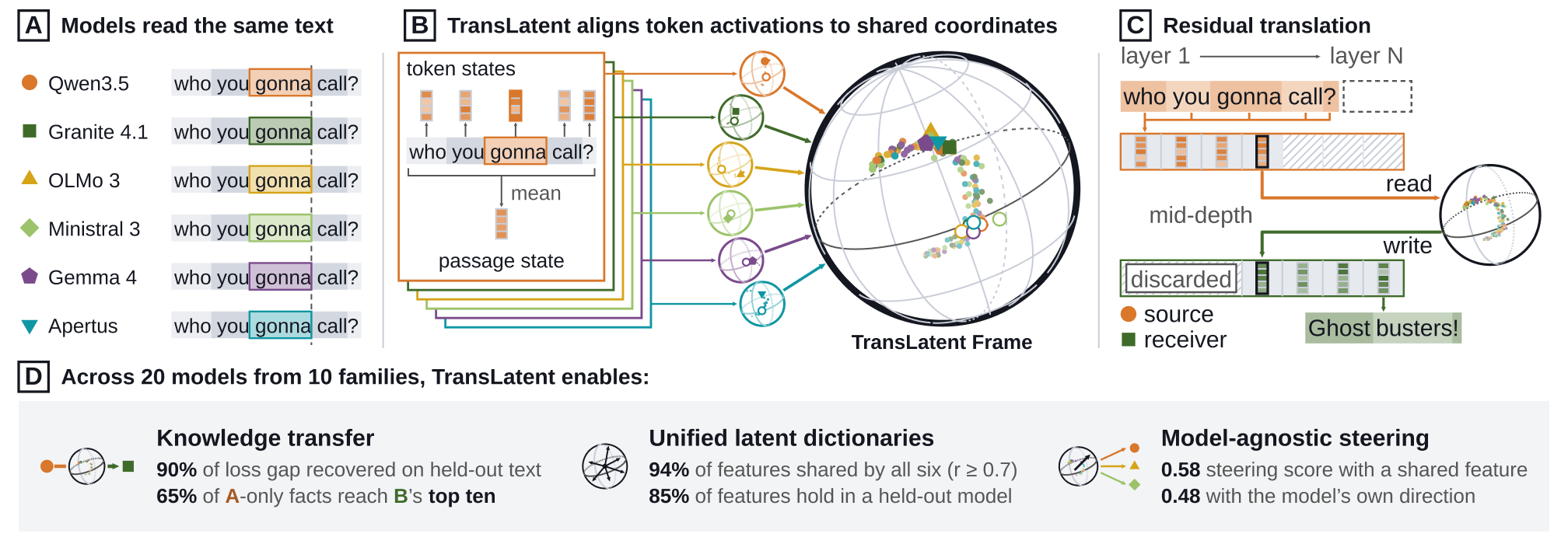}
  \caption{\textbf{\tool{} provides a unified coordinate frame for residual stream translation.}
(A) Models process the same text with different tokenizers, character offsets identify corresponding positions.
(B) We normalize mid-depth token and passage states and fit one orthogonal map per model into a shared frame.
(C) Reading from a source and writing into a receiver replaces the receiver's mid-depth states, after which its remaining layers continue next-token prediction.
(D) The same frame supports knowledge transfer, shared SAE features, and steering across model families.}
  \label{fig:idea}
\end{figure*}

\section{Introduction}
\label{sec:intro}

Language models with different architectures, tokenizers, and training data are constrained by a shared autoregressive objective to represent context useful for next-token prediction, and a rapidly growing body of work reports that their representations of matched inputs are similar \cite{pmlr-v44-li15convergent,Neural_Rep_Similar,PRH-pmlr-v235-huh24a,jha2025harnessing,lan2025quantifyingfeaturespaceuniversality,wang2024universalitystudyingmechanisticsimilarity}.
Similarity by itself does not establish whether one model can compute from another's representation or whether interpretability findings generalize across models. What successful transfer establishes about the geometry of the underlying representations is completely dependent on the form of the map. A flexible map can recover function by amplifying or suppressing directions independently, leaving the question of how much geometric structure the models share unresolved. We examine the representational similarity within the residual streams of 20 models. If independently trained models share a geometry there, one coordinate system extends to all of them. Establishing a unified coordinate system faces three key challenges:

\textbf{(1)} \emph{Existing maps between models do not establish a common geometry.} Model stitching tests whether one network can continue from another's intermediate activations through a fitted interface \citep{Model_Stitching_NEURIPS2021,pmlr-v267-smith25a}. A general linear map can amplify or suppress directions, changing distances and angles between states. High recovery through these methods establish functional compatibility through that map while leaving the underlying geometric similarity unresolved. Orthogonal maps preserve distances and angles in normalized coordinates. Prior work uses them to align embedding spaces \citep{pmlr-v306-achara26a}, transfer cross-lingual activations \citep{zhou2026crosslingualalignmentjointtraining}, and transfer factual recall through single-state swaps \citep{cheng2026platoskey}. We ask whether one jointly fitted frame with one map per model can support next-token prediction throughout held-out documents as effectively as separately fit pairwise rotations.

\textbf{(2)} \emph{Feature agreement is dependent on the learned interface.} Sparse autoencoders (SAEs) trained on the same activations can recover different feature sets across random seeds \citep{paulo2025sparseautoencoderstraineddata}. Fitting dictionaries separately across models confounds differences between their representations with differences in their dictionaries. SharedSAE learns a common dictionary with model-specific encoders and decoders \citep{ognev2026sharedsaefeaturedictionarylanguage}. These model-specific interfaces can map differently arranged states to the same feature. We instead fit and freeze the residual alignment before dictionary training, then apply the same encoder and decoder to every model's aligned states. We test whether these shared features agree on held-out passages and generalize to models never seen during dictionary training.

\textbf{(3)} \emph{Shared features can have differing neuron implementations.} Recent work identifies interpretable functions of individual MLP neurons and neuron groups \citep{tigges2026neurons,shilov2026largescaleneuroncommunitydiscovery}. Some findings also generalize across independent training runs. \citet{gurnee2024universalneuronsgpt2language} identify neurons that activate on the same inputs across independently trained GPT-2 models. Neurons that activate on the same inputs are still capable of contributing differently if they write in different directions within the residual stream. A shared \emph{representational basis} lets us identify a feature across models, trace back to its contributing neurons, and compare their write directions in these shared coordinates.

To address these gaps, we contribute:
\begin{enumerate}
\item \textbf{A shared residual-stream frame for computation and pooling.} We introduce \tool{}, which aligns six independently trained models through one orthogonal map per model and extends to 14 additional models spanning 135M--72B parameters. On held-out documents, pooling five sources recovers 93.5\% of the next-token loss gap against a mean-state baseline. A translated source recovers 89.9\% across the core models and 89.7\% across held-out models. Our alignment also supports fitting without paired text, factual knowledge transfer, and photograph captioning by text-only receivers.
\item \textbf{Interpretability artifacts that generalize across models.} We train one passage-level SAE in the shared frame, with no model-specific parameters or agreement term. Of its 507 active features, 478 are shared across all six core models, and the frozen dictionary averages 84.9\% feature agreement across the 14 additional models. The frame also supports supervised steering transfer and unsupervised steering from pooled passage states, reaching 97\% and 120\% of the respective within-model scores across the six core models (\S\ref{sec:hub}).
\item \textbf{Shared features with different neuron implementations.}
We discover that cross-family residual stream agreement increases with token span length, approaching agreement between independent runs of the same architecture for context that persists beyond 64 tokens. The shared frame lets us identify recurring features and compare how different models construct them. We trace shared passage features to their contributing MLP neurons and find that neurons matched by passage responses write in weakly aligned directions, even in independent trainings of the same architecture. Fine-tuning largely preserves these neuron implementations (\S\ref{sec:shared}).
\end{enumerate}
\section{Related Work}
\label{sec:related}

\paragraph{Similarity and functional alignment.}
Similarity measures quantify agreement between networks on matched inputs \citep{Neural_Rep_Similar,PRH-pmlr-v235-huh24a}, but do not establish whether one model can use another's representation \citep{groger2026revisiting}. Stitching tests this through a fitted interface \citep{Lenc_2015_CVPR,Model_Stitching_NEURIPS2021}, whose flexibility limits what successful transfer establishes about representation geometry \citep{pmlr-v267-smith25a}. We restrict the interface to an orthogonal map of normalized states.

\paragraph{Rotations and shared coordinate frames.}
Orthogonal maps align word embeddings across languages \citep{kementchedjhieva-etal-2018-generalizing,alaux2019unsupervisedhyperalignmentmultilingualword}. Related approaches construct shared spaces from unpaired text embeddings \citep{jha2025harnessing}, align vision and language embeddings without paired data \citep{schnaus2026sharedgeometryrosettastone}, and establish multi-way coordinate frames \citep{pmlr-v306-achara26a}. In language models, pairwise rotations support activation patching across languages \citep{zhou2026crosslingualalignmentjointtraining} and factual recall through single-token state swaps \citep{cheng2026platoskey}. 
The Plato's Key blog post is concurrent work and is the most similar to ours, suggesting that a unified coordinate frame may exist. Since its code and full method are not yet available, we implement an independent version of its single-token factual recall experiment and compare it against our approach in \S\ref{app:platoskey}. We fit one rotation per model into a single frame and evaluate it by the receiver's next-token loss with every mid-depth state replaced.

\paragraph{Cross-model dictionaries and steering.}
Cross-model dictionaries match independently fitted features \citep{lan2025quantifyingfeaturespaceuniversality}, train crosscoders \citep{lindsey2024sparse}, or learn model-specific encoders and decoders \citep{pmlr-v267-thasarathan25a,ognev2026sharedsaefeaturedictionarylanguage}. Steering directions and probes transfer through fitted activation maps \citep{pmlr-v267-oozeer25a,NEURIPS2025_4569a868}. \citet{armstrong2026interpretabilitymodelspecific} fit pairwise ridge maps on unlabeled prompts to transfer refusal steering and probes, demonstrating that transfer improves when the map is fitted on prompts representative of the task where the steering vector or probe is applied. We train one dictionary after residual alignment, with no model-specific parameters or agreement term, and use the same frame for next-token prediction and steering.

\paragraph{Shared features and their neuron implementations.}
Individual neurons and neuron groups can perform interpretable functions \citep{tigges2026neurons,shilov2026largescaleneuroncommunitydiscovery}, and neurons can respond to similar inputs across training seeds \citep{gurnee2024universalneuronsgpt2language} and model families \citep{dravid2026neuronpopulationsexhibitdivergent}. We trace shared passage features to their contributing neurons and compare their residual-stream write directions in our shared coordinates, supporting the shared \emph{representational basis} as a foundation for interpretability findings that generalize across models even when their \emph{neuron implementations} differ.

\section{Methodology}
\label{sec:method}

\subsection{Background}
\label{sec:background}

A transformer language model is organized around the \emph{residual stream}, given by one vector $\x \in \mathbb{R}^{d}$ per token position. The residual stream entering any hidden layer is an accumulation of the three components that write to it:
(1) \textbf{The token embedding}, which provides the initial value of the residual stream. This is a fixed vector that identifies the current token;
(2) \textbf{The attention heads}, which combine information across token positions using input-dependent attention weights and write the result into the stream;
(3) \textbf{The MLP neurons}, which read the stream at a fixed position and scales a fixed write direction with a nonlinear activation.
These components interact only through the residual stream, utilizing it as a communication channel that all reads from and writes to. The normalization applied before a read is architecture dependent. After these blocks, a final linear map reads the last block's residual stream to determine the top choices of next token.

Two essential properties of the residual stream motivate our approach. Residual states combine contributions from many attention heads and MLP neurons. We test whether independently trained models organize these contributions similarly after normalization, up to a change of coordinates. The architecture singles out individual neurons by applying a nonlinear activation to each one separately, so mixing their coordinates generally changes the computation.
These neurons write into a lower-dimensional residual stream (typically 10{,}000--20{,}000 neurons per block writing into roughly 4{,}096 dimensions), so different combinations of neuron implementations can produce the same residual state.

\subsection{Residual Stream Translation}

If two language models trained on the same task reach comparable representations of the same linguistic structure, the simplest relation that could exist between their residual streams is one of rotation. In this work we test this relationship directly. We perform residual stream translation by assigning each model four components:
(1) a mean state $\bmu_m$, which centers its residual activations;
(2) a diagonal matrix $\mathbf{T}_m$ of per-coordinate units, computed from the model alone;
(3) a scalar $n_m$, the mean norm of its unit-scaled, centered states;
(4) a map $\Q_m \in \mathbb{R}^{d_m \times D}$ into a shared frame of width $D=4{,}096$, with orthonormal rows when $d_m\leq D$ and orthonormal columns when $d_m>D$.

Together these components define the necessary \emph{read} and \emph{write} operations to and from a shared coordinate frame:

\begin{equation}
\begin{aligned}
\mathbf{u}
&= \tfrac{1}{n_m}\Q_m^{\top}\mathbf{T}_m(\x_m-\bmu_m),\\
\hat{\x}_m
&= \bmu_m+n_m\mathbf{T}_m^{-1}\Q_m\mathbf{u}.
\end{aligned}
\label{eq:readwrite}
\end{equation}

and therefore a translation between any two models $A \to B$:

\begin{equation}
\hat{\x}_B
=
\bmu_B+\frac{n_B}{n_A}
\mathbf{T}_B^{-1}\Q_B\Q_A^{\top}
\mathbf{T}_A(\x_A-\bmu_A).
\label{eq:translate}
\end{equation}

Square rotations preserve distances and angles in the normalized coordinates. Reading a state into the frame and writing it back into the same model is lossless when $d_m\leq D$. Translation between models whose streams both have width $D$ also admits an exact reverse. Passing through a narrower model, or compressing a stream wider than $D$ is capable of discarding directions. We evaluate how differences in residual-stream width affect round-trip reconstruction and next-token recovery in \S\ref{app:roundtrip}.

\subsection{Aligning the residual streams}
\label{sec: alignment}

\paragraph{Scaling the stream.} We collect the residual states leaving one mid-depth block, excluding each document's first position because its state is an outlier in several models. We compute $\bmu_m$ from these fitting states. Each centered coordinate is then multiplied by $t_{m,i}=\sqrt{g_{m,i}/\sigma_{m,i}}$, where $\sigma_{m,i}$ is its standard deviation and $g_{m,i}$ measures the gain with which the next block reads it. We compute each coordinate's scaling factor independently for each model (\S\ref{app:units}). We divide the resulting states by their mean norm $n_m$, giving $\tilde{\x}_m=\mathbf{T}_m(\x_m-\bmu_m)/n_m$. These normalization components remain fixed while we fit $\Q_m$.

\paragraph{Fitting the stream.} For the paired fit, every model reads the same corpus. We match positions by character offset across tokenizers. Each token of model $B$ is paired with the last token of model $A$ ending at or before it so that the states represent comparable prefixes. We minimize the squared distance between their normalized, rotated states, summed over all pairs of models.

\begin{equation}
\min_{\{\Q_m\}} \; \sum_{A \neq B} \; \sum_{(i,j) \in \mathcal{P}_{AB}}
\left\| \Q_A^{\top}\tilde{\x}_{A,i} - \Q_B^{\top}\tilde{\x}_{B,j} \right\|^2 ,
\label{eq:gpa}
\end{equation}

where $\mathcal{P}_{AB}$ is the set of paired positions, pooled over documents. The problem depends on the data only through one $d_A \times d_B$ matrix per pair of models, and no position needs to be shared by all models at once.

\paragraph{Rotating the stream.} We solve the core alignment by generalized Procrustes analysis \citep{Gower1975GeneralizedPA}. With every other rotation held fixed, the optimal $\Q_m$ has a closed form: if
$\mathbf{U}\boldsymbol{\Sigma}\mathbf{V}^{\top}$ is the singular value
decomposition of $\sum_{B \neq m}\mathbf{C}_{mB}\Q_B$, then
$\Q_m = \mathbf{U}\mathbf{V}^{\top}$. 
Here $\mathbf{C}_{mB}$ accumulates cross moments of the normalized states over the paired positions involving models $m$ and $B$ in \autoref{eq:gpa}.
We initialize one model at the identity and each other model by this step against it, then sweep over the models until its relative change falls below $10^{-7}$ of its value, which takes between 4 and 43 sweeps. The solution is defined up to one rotation common to all models, which leaves every translation $\Q_B\Q_A^{\top}$ unchanged. These updates fit the maps from activations alone, with the language-model weights fixed.

\paragraph{Joint Token and Passage Fitting.} Starting from the token-only solution, we run twelve further Procrustes sweeps with equal weight on token and passage terms. Passage states average residual activations within shared character windows, aligning context over longer spans. We use this \emph{joint frame} by default and describe the windows and fitting data in \S\ref{sec:setting}, providing comparisons in \S\ref{app:frames}.

\paragraph{Aligning the stream with no reference.} To test whether the rotation is a property of the models shared representation or of the paired fitting procedure, we also fit a token-only frame from disjoint document sets, with no document read by two models. We initialize the maps from each model's mean residual states for ten token strings shared across their tokenizers. We use entropic optimal transport to estimate matches between the models' contextual states \citep{NIPS2013_af21d0c9}, then update the maps from these matches with Procrustes alignment \citep{pmlr-v89-grave19a}. We repeat the fit from five initializations and choose the one with the lowest transport cost on held-out states. We give the full procedure in \S\ref{app:unpaired} and report recovery in \S\ref{sec:discovery}.

\section{Experiments}
\label{sec:experiments}

Across six core models and 14 additional models, we demonstrate that \tool{} enables computation transfer, shared interpretability artifacts, and exploration of their neuron implementations.

(1) \textbf{Knowledge and computation transfer across models.} We discard a receiving model's \emph{entire} residual stream up to the mid-depth layers and replace it with a translated source model's state at all aligned positions within the same document, showing that residual stream translation recovers 89.9\% of the next-token loss gap on documents held out from the fitting procedure. The \tool{} coordinate frame lets receiving models recover unknown facts and allows for text-only models to describe photographs only seen through a multi-modal source model's mid-depth states (\S\ref{sec:transfer}).
(2) \textbf{Dictionaries and probes that generalize across models.} A single sparse dictionary trained after \tool{} alignment identifies unsupervised features that activate on the same held-out text across all six models. The frozen dictionary achieves 94.8\% feature agreement in leave-one-out tests and 84.9\% across 14 additional models spanning 135M--72B parameters. Linear probes transfer across models, and shared unsupervised features steer generation in all six core models (\S\ref{sec:hub}, \S\ref{app:probes}).
(3) \textbf{Shared representations and their neuron implementations.} \tool{} reveals models agree most strongly on features that persist across passages. At spans longer than 64 tokens, agreement across model families approaches the agreement between independent training runs of the same architecture. \tool{}'s write maps into each model's residual stream coordinates allows us to trace these shared features back to their varied neuron implementations and compare their write directions across models. Neurons that respond to similar passages write in weakly aligned directions, even across independent training runs of the same architecture (\S\ref{sec:shared}).

\subsection{Experimental Setup}
\label{sec:setting}

\paragraph{Models and data.} We evaluate six independently trained open-weight base models in our core experiments: Qwen3.5~9B, Granite~4.1~8B, OLMo~3~7B, Ministral~3~8B, Apertus~8B, and Gemma~4~12B. For each model, we read and write the residual stream at one mid-depth block (\autoref{tab:models-details}). We fit the main coordinate frame on activations from 125 English web documents from FineWeb-Edu, matching token positions by character offset across tokenizers ((about 46{,}000 paired positions per model pair). We exclude the first position of each document because its residual norm is an outlier in several models. We fit the rotations from activations alone and evaluate them on documents and tasks withheld from fitting (\S\ref{app:domains}). We attach 14 additional models spanning 135M--72B parameters by fitting one map each to the frozen frame (\S\ref{app:attach}).

\paragraph{Joint fitting procedure.} Token states are dominated by content that changes from one token to the next, where models agree the least (\S\ref{sec:span}) and differing tokenizers make paired positions only approximately comparable. To reduce the influence of token-to-token variation, we supplement the token-only fit with 233{,}786 passage states from 13{,}775 additional FineWeb-Edu documents. We average residual states in 200-character windows, starting a new window every 100 characters across all tokenizers. We run 12 additional Procrustes sweeps with equal weight on token and passage states. The resulting \emph{joint frame} raises held-out cosine similarity from 0.48 to 0.52 for tokens and from 0.60 to 0.73 for passages, and improves next-token recovery slightly from 0.888 to 0.899. The passage-only fit reaches 0.50 for tokens and 0.75 for passages. We use the joint frame by default and compare all three fits in \S\ref{app:frames}.

\paragraph{Translation baselines.} The \emph{ridge map} minimizes regularized squared error on the receiver's residual states \citep{armstrong2026interpretabilitymodelspecific,pmlr-v267-ramesh25a}. We evaluate ridge maps fitted on token states and on token and passage states. The \emph{loss-trained stitch} minimizes the receiver's next-token loss on 1{,}500 additional paired documents \citep{Model_Stitching_NEURIPS2021,baek2025investigating}. For $M$ models, each baseline fits $M(M-1)$ directed maps, while \tool{} fits $M$ maps into a shared frame. Both baselines can amplify or suppress directions independently, changing the geometry of the source states. Square \tool{} rotations preserve distances and angles in normalized coordinates. For alignment without paired text, we compare against published unsupervised aligners, including VecMap (\autoref{tab:unpaired}).

\paragraph{Metrics.} \textit{Recovery.} To demonstrate that \emph{function} can transfer between models, we follow \citep{Model_Stitching_NEURIPS2021} and measure the increase in the receiving model's held-out loss after replacing its native states \citep{Model_Stitching_NEURIPS2021}. Throughout the paper, we use \emph{recovery} to refer to the fraction of the loss gap between the mean-state baseline and the receiver's native loss that residual stream translation recovers. \textit{Steering.} To evaluate the effectiveness of our steering vectors, we adapt AxBench's evaluation metric \citep{wu2025axbenchsteeringllmssimple}. An LLM judge rates each continuation from 0 to 2 according to rubrics on target-concept expression and fluency. We combine these scores through their harmonic mean, which penalizes continuations that express the target concept at the expense of the outputs fluency. Since our experiments evaluate text continuations that start from neutral prompts, we omit AxBench's instruction following score.

\begin{figure*}[t]
\centering
\includegraphics[width=\textwidth]{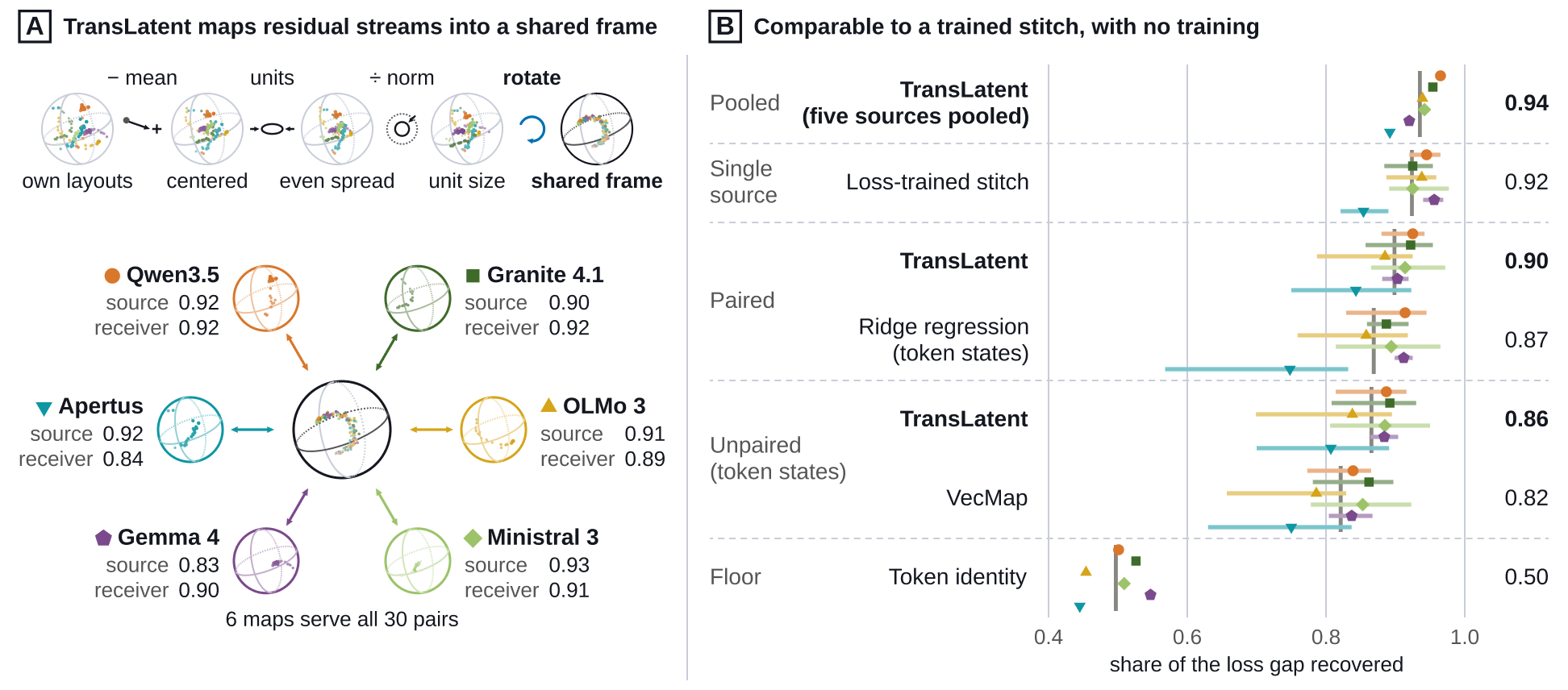}
\caption{\textbf{One map per model supports next-token prediction across all 30 directed pairs.}
(A) Centering, coordinate scaling, norm scaling, and rotation place each model's states into the shared coordinate frame. Values are mean recovery with each model as a source or receiver.
(B) Recovery is the fraction of the next-token loss gap between mean-state and native-state prediction closed by translated states on held-out documents. Colored bands show the range for individual receivers. The paired \tool{} result uses the joint token-and-passage frame; unpaired methods use token states. The \emph{token-identity baseline} supplies the receiver's average state for the current token.}
\label{fig:translation}
\end{figure*}

\subsection{Residual Stream Translation Between Models}
\label{sec:transfer}

\paragraph{Can one model continue from another model's translated residual states?} We demonstrate that residual stream translation enables for the transfer of \emph{function} and \emph{knowledge} between models in a manner that is independent of the input \emph{modality} by fitting six models to a mid-depth \tool{} frame (Fig. \ref{fig:translation}).

\subsubsection{Function transfer on held-out text.}
\label{sec:doc-transfer}

\paragraph{\tool{} recovers 89.9\% of the next-token loss gap on held-out documents.}
After aligning the residual streams (\S\ref{sec:method}), we measure the next-token loss that is recovered after injecting another model's state at a mid-depth layer on held-out documents.
Across all 30 directed pairs, mean recovery is 89.9\% (95\% CI: 89.2--90.5\%). In comparison, the token-identity baseline supplies only the receiver's mean mid-depth state for each token and recovers 49.7\% of the gap. The remaining 50.3\% reflects the predictive benefit of the contextual information computed by the receiver's earlier blocks. Replacing these lexical states with contextualized source states from another model through \tool{} closes roughly 79.9\% of that remaining gap (\autoref{fig:translation},\autoref{tab:allpairs}). Applying the same rotations to states from an unrelated document raises next-token loss above the mean state baseline, while a randomly initialized source model recovers only 7\% of the loss gap. These controls demonstrate that the alignment needs source states that encode activations on comparable text. Since our method explicitly discards the token embeddings and the residual stream up to the mid-depth layer, the translation \emph{must} pass a representation that is \emph{functionally equivalent} to the receiver's own for the downstream attention and MLP blocks across all six models.

\paragraph{Pooling \tool{} states raises recovery to 93.5\%.} The shared frame lets us average the other five models' states before writing them into the receiver. Pooling recovers 93.5\% of the next-token loss gap, compared with 92.4\% for single-source loss-trained stitches. A single \tool{} source recovers 89.9\%, against 86.9\% for ridge fitted on token states and 90.9\% for ridge fitted on token and passage states (\autoref{fig:translation}, \autoref{tab:allpairs}). In normalized coordinates, the pairwise maps retain only 61--67\% of each states original nearest activation neighbors, with their scaling varying by more than a factor of 30 across directions. Each set of 30 pairwise maps contain 493 Million fitted entries, compared with \tool{}'s 100M.

\paragraph{There and back again.} We measure what is lost in translation by sending model \(A\)'s states to model \(B\) and back (\(A \to B \to A\)). Ridge maps and loss-trained stitches fit each direction separately, and their round trips on the 20 directed equal-width pairs both retain 48\% of the original residual state variance with either baseline. Reversing the \tool{} translation recovers the original state up to numerical precision and restores the receiver's original next-token loss. While a square, full rank ridge map is invertible, its inverse is constrained by the direction of the fit. When used directly for reverse \(B \to A\) translation, the inverted ridge map reaches a higher loss than the receiver's mean-state baseline in 29 of 30 directed pairs. Reversing the loss-trained fits also gives higher loss than the mean-state baseline in 26 of 30 directed pairs. To measure how the round trip affects prediction compared to the original recovery, we compare the direct translation against the next-token prediction after a round trip (\(A \to B \to A \to B\)). Across all 30 pairs, recovery falls from 86.9\% to 75.9\% for token-state ridge maps and from 92.4\% to 82.9\% for loss-trained stitches. Recovery with \tool{} remains at 89.9\% to the reported precision. (Figure~\ref{fig:translation}) \S\ref{app:roundtrip}.

\subsubsection{Alignment Robustness}
\label{sec:discovery}

\paragraph{Translation works without paired token positions.} We initialize the token-only frame with ten shared token strings and refine it by matching distributions of contextual states from documents read separately by each model. Across 30 directed pairs, five initializations yield 86.1--86.5\% recovery, compared with 88.8\% for the paired token-only fit. Pairing adds 2.3--2.7 percentage points of recovery. VecMap, the strongest published aligner we evaluated, recovers 82.1\% (\S\ref{app:unpaired}, \autoref{tab:unpaired}).

\paragraph{\tool{} frame generalizes to held-out models.} We fit the joint frame on five models, freeze it, and attach the sixth by fitting its rotation. Averaged over the six held-out models, recovery reaches 89.9\% when they serve as sources and 89.8\% when they serve as receivers. Fourteen additional models spanning 135M--72B parameters recover 90.7\% as sources and 88.7\% as receivers (\S\ref{app:attach}).

\subsubsection{What Content Transfers Across Models?}
\label{sec:content}

\begin{table}[!htbp]
\centering
\small
\caption{\textbf{Translated states convey unknown facts and image content.}
\textit{Facts}: top-$k$ answer-token accuracy on facts known to the source but unknown to the receiver, averaged over 30 directed pairs.
\textit{Photographs}: top-$k$ CLIP retrieval among 100 COCO images using text-only receivers' generated descriptions, averaged over nine pairs. 
Source descriptions provide a reference. Protocols and per-pair results appear in \S\ref{app:facts} and \S\ref{app:images}.}
\label{tab:meaning}
\setlength{\tabcolsep}{4pt}
\resizebox{\columnwidth}{!}{%
\begin{tabular}{@{}lrrrr@{}}
\toprule
 & \multicolumn{2}{c}{Unknown Facts} & \multicolumn{2}{c}{Photographs} \\
\cmidrule(lr){2-3}\cmidrule(l){4-5}
 & top-1 & top-10 & top-1 & top-10 \\
\midrule
Receiver's own states & 0.00 & 0.00 & -- & -- \\
Source's description & -- & -- & 0.79\,{\scriptsize$\pm$0.00} & 1.00\,{\scriptsize$\pm$0.00} \\
Other content       & 0.00\,{\scriptsize$\pm$0.00} & 0.01\,{\scriptsize$\pm$0.00} & 0.00\,{\scriptsize$\pm$0.00} & 0.08\,{\scriptsize$\pm$0.01} \\
Token-state ridge   & 0.09\,{\scriptsize$\pm$0.02} & 0.41\,{\scriptsize$\pm$0.05} & 0.18\,{\scriptsize$\pm$0.06} & 0.45\,{\scriptsize$\pm$0.09} \\
Loss-trained stitch.         & 0.20\,{\scriptsize$\pm$0.02} & 0.66\,{\scriptsize$\pm$0.03} & 0.23\,{\scriptsize$\pm$0.06} & 0.51\,{\scriptsize$\pm$0.10} \\
\tool{}             & 0.21\,{\scriptsize$\pm$0.03} & 0.65\,{\scriptsize$\pm$0.04} & 0.29\,{\scriptsize$\pm$0.07} & 0.58\,{\scriptsize$\pm$0.10} \\
\bottomrule
\end{tabular}}
\end{table}

To test what the translated states themselves convey, we test whether translated residual states let the receiver recover information from an input seen only by a source model. We provide a factual prompt or photograph only to the source and write its translated states into the receivers representation (\autoref{tab:meaning}).

\paragraph{\tool enables Factual Knowledge Transfer.} We select CounterFact \citep{meng2022locating} prompts where the first token of the correct answer ranks first for the source and outside the top ten for the receiving model. After the residual stream translation, the receiver ranks that token first in 21\% of cases and in its top ten in 65\%, averaging over the 30 model pairs. Ridge achieves 9\% top-1 and 41\% top-10 accuracy, while the loss-trained stitch achieves 20\% and 66\%. Translating states from an unrelated prompt yields only 1\% top-10 accuracy (\S\ref{app:facts}).

\paragraph{Translation extends across modality.} We pass the same 100 MS COCO \texttt{val2017} photographs for all nine source--receiver pairs into three multimodal sources (Qwen3.5~9B, Ministral~3~8B, and Gemma~4~12B). 
For each source, three text-only receivers (Granite~4.1~8B, OLMo~3~7B, and Apertus~8B) generate captions from the translated states at the image-token positions. For each caption, we rank the original photograph among 100 candidates by CLIP similarity.
Across nine directed pairs, \tool{} retrieves the correct photograph in 29\% of cases at rank one and in 58\% within the top ten. Ridge reaches 18\% and 45\%, respectively, and the loss-trained stitch reaches 23\% and 51\%. Top-1 retrieval with \tool{} ranges from 2\% to 64\% across model pairs ((\S\ref{app:images})).
\begin{figure*}[!t]
\centering
\includegraphics[width=\textwidth]{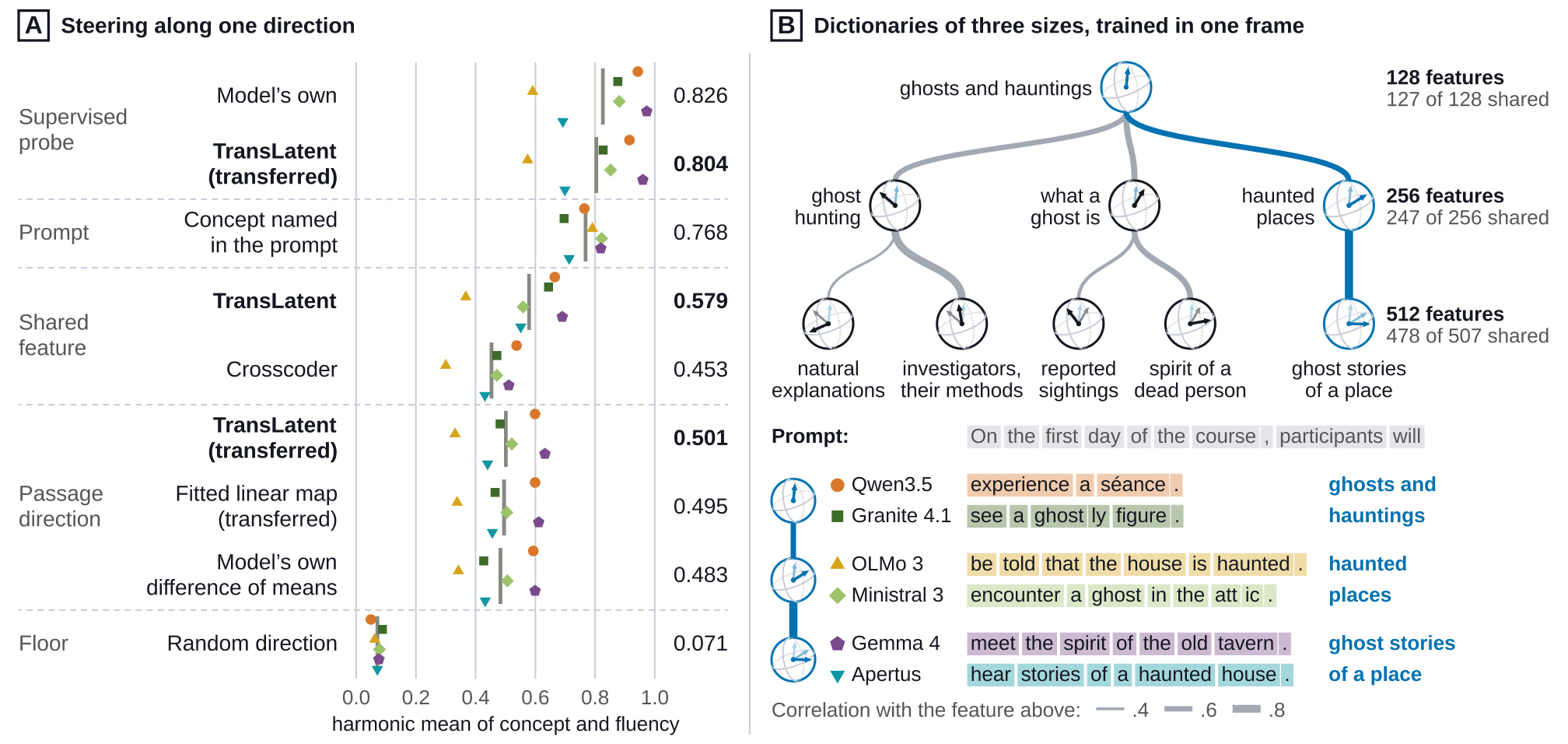}
\caption{\textbf{Shared passage features support steering across models.}
(A) Steering performance combines concept expression and fluency through their harmonic mean. Shared SAE directions are compared with crosscoder features, transferred difference-of-means directions, receiver-specific directions, random directions, and directly prompting the concept name.
(B) Separately trained dictionaries at three sizes identify increasingly specific features within the illustrative topic of ghosts and hauntings (fitting corpus enriched so that 17\% of fit documents concern ghosts and hauntings). Edges link features across dictionary sizes by held-out activation correlation; thicker edges indicate stronger correlation. Example continuations illustrate steering along these highlighted feature directions in all six core models.}
\label{fig:dictionary}
\end{figure*}

\subsection{\tool{} Enables a Shared Interpretability Basis}
\label{sec:hub}

Supervised linear probes and sparse autoencoders are fitted to the residual representation of a single model at a time. We show that the \tool{} coordinate frame provides a shared basis for interpretability artifacts that seamlessly generalize across models. We test this through fitting a sparse auto-encoding dictionary on the shared representation of these six models.

In addition to demonstrating steering along \emph{unsupervised} features that are shared by these models, we also show that residual translation allows \emph{supervised} linear probes to generalize across open-weight models in \S\ref{app:probes}.

\subsubsection{Shared Features across Models}
\label{sec:shared-features}

\paragraph{One dictionary identifies features shared by all six models.} We train a single TopK sparse autoencoder on pooled, aligned passage states, with 16 active features per state. We define a feature as \emph{shared} within this dictionary if its activation over equivalent passage windows correlates at 0.7 or more between \emph{every} pair of models (\autoref{tab:dictsizes}). The feature correlations are measured on held-out passage windows across all 15 unordered model pairs. Of the 507 active features in the 512-feature dictionary, 478 (94\%) meet this criterion. The shared features we discover reflect long-running context surrounding the passage: with the most interpretable being topics (inflation and central banks,
software platforms, sports rules), rhetorical modes (definitions, safety instructions, reported study statistics), stance (problems and harms, advantages), and document types (site boilerplate, legal disclaimers). See \autoref{fig:dictionary} for steering results and example features.

\paragraph{The shared frame increases feature agreement at comparable reconstruction accuracy.} At dictionary width 512, matching features from separately trained dictionaries and training a crosscoder each yield 13\% shared features, compared with 94\% in the joint frame. All three methods explain about 40\% of passage-state variance. Applying the same dictionary training procedure to unaligned states yields zero shared features. Using the frame fitted without paired token positions yields 80\% (\S\ref{app:dictcontrols}).

\subsubsection{The dictionary generalizes to held-out models.}
\label{sec:dic-generalization}

\paragraph{A new model can use the frozen dictionary through its rotation.} We fit the frame and dictionary on five models, freeze both, and attach the sixth by fitting its rotation. 
Across the six leave-one-out tests, 94.8\% of features meet the agreement criterion in the held-out model. 
The frozen dictionary explains 94.7\% as much variance as a dictionary fitted to that model's own states (\autoref{tab:attach}). 
We also attach 14 additional models spanning 135M--72B parameters to the full six-model frame. The frozen dictionary averages 84.9\% feature agreement across these models (\autoref{tab:app-dict-attached}).

\begin{table}[t]
\centering
\small
\caption{\textbf{One aligned SAE identifies shared passage features.}
Percentage of active features with activation correlation at $r \geq 0.7$ across all 15 model pairs.
Sharing is reported as mean $\pm$ standard deviation over three seeds.
FVE is held-out variance explained at 512 features.}
\label{tab:dictsizes}
\setlength{\tabcolsep}{3pt}
\resizebox{\columnwidth}{!}{%
\begin{tabular}{@{}lrrrrr@{}}
\toprule
 & \multicolumn{4}{c}{Shared across six models (\%)} & FVE \\
\cmidrule(lr){2-5}\cmidrule(l){6-6}
SAE Size & 128 & 256 & 512 & 1{,}024 & 512 \\
\midrule
Matched
& 23.0\,{\scriptsize$\pm$2.1}
& 18.8\,{\scriptsize$\pm$0.3}
& 12.6\,{\scriptsize$\pm$0.3}
& 10.5\,{\scriptsize$\pm$0.7}
& 0.41 \\

Crosscoder
& 26.3\,{\scriptsize$\pm$2.0}
& 14.6\,{\scriptsize$\pm$1.5}
& 13.2\,{\scriptsize$\pm$1.4}
& 13.2\,{\scriptsize$\pm$0.5}
& 0.40 \\

\tool{} (unpaired)
& 93.2\,{\scriptsize$\pm$1.2}
& 88.3\,{\scriptsize$\pm$0.7}
& 79.5\,{\scriptsize$\pm$0.5}
& 58.2\,{\scriptsize$\pm$0.7}
& 0.36 \\

\tool{}
& \textbf{99.0}\,{\scriptsize$\pm$0.5}
& \textbf{97.1}\,{\scriptsize$\pm$0.9}
& \textbf{94.1}\,{\scriptsize$\pm$0.6}
& \textbf{85.7}\,{\scriptsize$\pm$1.0}
& 0.40 \\
\bottomrule
\end{tabular}
}
\end{table}

\subsubsection{Steering models along shared features}
\label{sec:steering}

\paragraph{The same feature direction steers all six models.}
We sample 50 shared dictionary features and write each feature direction into each model's residual stream through its rotation. We select the steering strength on ten neutral prompts and score the resulting continuations on ten held-out prompts (\S\ref{app:steering}). Shared directions achieve a mean steering score of 0.58, compared with 0.48 for directions computed from each receiver's own difference of means and 0.07 for length-matched random directions. The paired improvement over the receiver's own direction is 0.10 (95\% CI, 0.06--0.13).

\paragraph{Steering also generalizes to held-out models.} We fit the frame and dictionary on five models, then steer the sixth using directions from the frozen dictionary mapped through its rotation. These directions score 0.52 on average across the six held-out models, compared with 0.46 for each held-out model's own difference-of-means directions.

\paragraph{Supervised steering vectors also transfer.} Directions computed from written examples in one model score 0.804 after translation across the 30 directed pairs, compared with 0.826 for directions computed in the receiver and 0.768 for naming the concept in the prompt (\S\ref{app:directions}, \S\ref{app:steerresults}). We evaluate supervised linear-probe transfer in \S\ref{app:probes}.

\FloatBarrier

\begin{figure}[!t]
  \centering
  \includegraphics[width=\columnwidth]{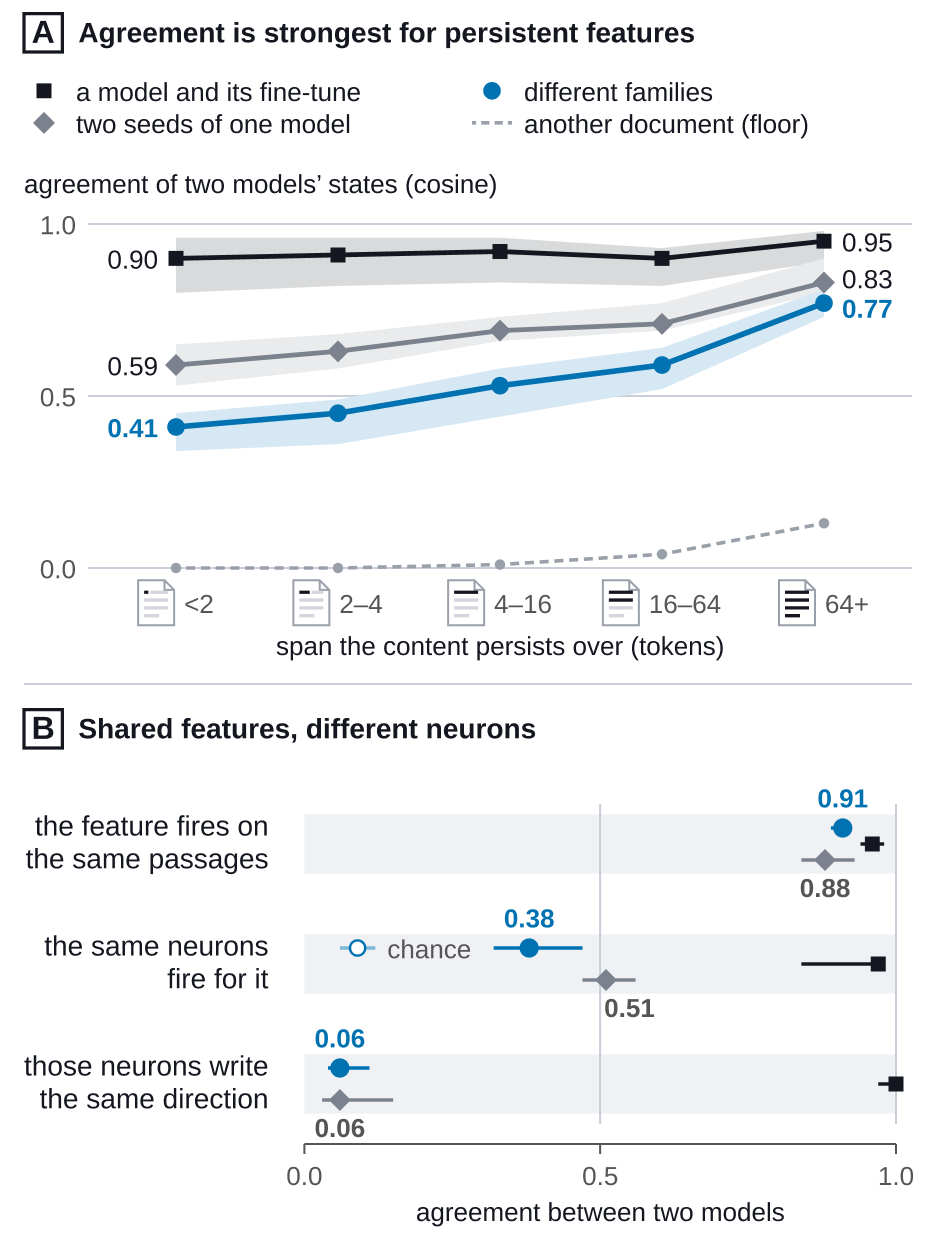}
  \caption{\textbf{Models share persistent context features through different neuron implementations.}
(A) After subtracting the token-identity component, cross-family residual cosine increases with the span over which the signal varies, approaching agreement between independent runs of the same architecture beyond 64 tokens. Unrelated documents provide a control.
(B) We compare shared feature activations, matched neuron activations, and neuron write directions across families, independent training runs, and fine-tunes. Write-direction cosine is adjusted by the sign of that correlation. Values are medians.}
  \label{fig:shared-features}
\end{figure}

\subsection{Shared Representation, Private Implementation}
\label{sec:shared}

\subsubsection{Cross-Model Agreement Increases with Token Span Length}
\label{sec:span}

\paragraph{Models agree most on persistent context.} We subtract each model's mean residual state for the current token and split the remaining signal into five scales, ranging from tokens to passages. For each band, we measure cosine similarity between the translated source component and the receiver's native component at corresponding positions. Across model families, similarity rises from 0.41 in the fastest band to 0.77 for components that vary over spans longer than 64 tokens. At that scale, cross-family agreement approaches the 0.83 observed between independent training runs of the same architecture. Comparing states from unrelated documents yields a cosine of 0.13 in the slowest band (\autoref{fig:shared-features}, \S\ref{app:bands}).

\subsubsection{Shared Features Have Different Neuron Implementations}
\label{sec:neurons}

\paragraph{Neurons that respond to similar passages write in different directions.} A shared feature gives us a common quantity to trace across models. For each shared feature, we identify the 100 neurons that contribute most to it in each model. We match each source neuron to the receiver neuron with the highest absolute activation correlation across passages across all receiver neurons (\S\ref{app:neurons}). We then compare their write directions in the shared frame, adjusting the cosine by the sign of the activation correlation. Across model families, the median activation correlation is 0.91 for the shared features and 0.38 in magnitude for the matched neurons. The matched neurons' median write-direction cosine is 0.06.

\paragraph{The same architecture implements shared features differently across seeds.} Independent runs of the same architecture show a similar pattern: feature activations correlate at 0.88, matched neuron activations at 0.51 in magnitude, and their write directions again have a median cosine of 0.06. We find that the same passage features reoccur across training runs, but even the neurons of identical architectures write to them in different directions (\autoref{fig:shared-features}).

\FloatBarrier
\section{Conclusions}
\label{sec:conclusions}

We demonstrate that the unified coordinate frame provided by \tool{} enables both computation and interpretability artifacts through the underlying shared geometry of
residual layer activations in language models. After normalization, one orthogonal map per model lets a receiver continue next-token prediction from another model's mid-depth states. A single source recovers 89.9\% of the loss gap between mean-state and native-state prediction, and pooling five sources raises recovery to 93.5\%. The frame also transfers factual and image content, supports alignment without paired text, and accommodates 14 additional models spanning 135M--72B parameters.

The same \tool{} frame supports training sparse dictionaries whose features agree across models, generalize to held-out models, and steer generation through shared directions. These features recur even when their contributing neurons write in weakly aligned directions, including across independent runs of the same architecture. Our results support a shared \emph{representational basis} for interpretability findings that can be defined once, tested across models, and traced to each model's neuron implementation. These recurring, causally transferable features point toward a shared empirical ground truth for interpretability, addressing the lack of a common reference for validating findings across independently trained models.

\bibliography{references}
\bibliographystyle{icml2026}

\newpage
\appendix
\onecolumn
\clearpage
\setcounter{section}{0}
\renewcommand{\thesection}{\Alph{section}}
\renewcommand{\thesubsection}{\thesection.\arabic{subsection}}
\renewcommand{\thetable}{A\arabic{table}}
\renewcommand{\thefigure}{A\arabic{figure}}
\setcounter{table}{0}
\setcounter{figure}{0}
\renewcommand{\theHtable}{appendix.\arabic{table}}
\renewcommand{\theHfigure}{appendix.\arabic{figure}}

\section{Appendix}
\label{app:Appendix}

\subsection{Models, data and the frame}
\label{app:setup}

\subsubsection{Models}
\label{app:models}

\begin{table}[H]
\centering
\small
\caption{\textbf{Six core base models.}
We read and write the residual stream leaving the indicated block,
indexed from zero. The shared frame has width $D=4{,}096$.
Additional models attached to the frozen frame are listed in
\S\ref{app:attach}.}
\label{tab:models-details}
\setlength{\tabcolsep}{4pt}
\begin{tabular}{@{}llrrrl@{}}
\toprule
Model & Developer & Blocks & Width & Block & Notes \\
\midrule
Qwen3.5 9B
& Qwen & 32 & 4{,}096 & 16
& Hybrid linear attention; multimodal \\
Granite 4.1 8B
& IBM & 40 & 4{,}096 & 20
& No start token \\
OLMo 3 7B
& AI2 & 32 & 4{,}096 & 16
& Post-sublayer norms only \\
Ministral 3 8B
& Mistral & 34 & 4{,}096 & 17
& Multimodal \\
Apertus 8B
& Swiss AI & 32 & 4{,}096 & 16
& A single coordinate holds 91\% of variance \\
Gemma 4 12B
& Google & 48 & 3{,}840 & 24
& Has Pre- and post-sublayer norms; multimodal \\
\bottomrule
\end{tabular}
\end{table}

\subsubsection{Fitting and evaluation data}
\label{app:data}

\begin{table}[H]
\centering
\small
\caption{\textbf{Fitting and evaluation splits.}
Documents are drawn from FineWeb-Edu. The document sets are disjoint.
Only the loss-trained stitch uses the additional 1{,}500 documents;
\tool{} does not use them.}
\label{tab:app-data}
\setlength{\tabcolsep}{5pt}
\begin{tabular}{@{}lrrp{0.48\linewidth}@{}}
\toprule
Split & Documents & Passage windows & Use \\
\midrule
Token fitting
& 125 & --
& Estimate normalization and fit token alignments. \\
Token evaluation
& 125 & --
& Evaluate held-out whole-document next-token recovery. \\
Passage fitting
& 13{,}775 & 233{,}786
& Fit the passage term of the joint frame and train dictionaries. \\
Passage evaluation
& 725 & 12{,}197
& Measure feature agreement and reconstruction on held-out passages. \\
Stitch training
& 1{,}500 & --
& Optimize pairwise stitches on the receiver's next-token loss. \\
\bottomrule
\end{tabular}
\end{table}

\begin{table}[H]
\centering
\small
\caption{\textbf{Constructing comparable token and passage states.}
Character offsets establish correspondence across different tokenizers.}
\label{tab:app-state-construction}
\setlength{\tabcolsep}{5pt}
\begin{tabular}{@{}p{0.20\linewidth}p{0.75\linewidth}@{}}
\toprule
Component & Procedure \\
\midrule
Token correspondence
& For each receiver token, select the last source token ending at or
before the receiver token's ending character offset. This has
approximately 46{,}000 paired positions per model pair in the token
fitting set. \\[3pt]
First position
& Exclude the first token position of every document from fitting
and evaluation because its residual state is an outlier in several
models. \\[3pt]
Passage windows
& Average residual states within 200-character windows, starting a
new window every 100 characters. Shared character boundaries align
windows across tokenizers. Exclude the first window of each document
and windows containing fewer than eight tokens. \\
\bottomrule
\end{tabular}
\end{table}

\subsubsection{Unit rule}
\label{app:units}

Before the rotation, we multiply each centered residual coordinate by $t_{m,i}=\sqrt{g_{m,i}/\sigma_{m,i}}$, with $\sigma_{m,i}$ being its standard deviation over fitting positions and $g_{m,i}$ being the estimate of the scaling applied to that coordinate by the next block's input normalization. We estimate the gain by passing random vectors through that block's input normalization layer and bounding it to between $1/16$ and $16$ times its median. For models that read the stream without input normalization (OLMO~3), we set this value to one. Each model determines its own statistics here, so computing these scaling factors requires no paired activations.
We then divide the scaled states by their mean norm $n_m$ before applying the rotation.

\begin{table}[H]
\centering
\small
\caption{\textbf{Read-aware coordinate scaling improves recovery.}
We compare fourteen unit rules by fitting token-only frames on 90 fitting documents and evaluating the recovery on the remaining 35. The two highest-scoring rules are shown, with the other twelve scoring
lower on validation. The final column reports the recovery on seven additional models that did not participate in rule selection.}
\label{tab:app-units}
\setlength{\tabcolsep}{6pt}
\begin{tabular}{@{}llrr@{}}
\toprule
Rule & Coordinate multiplier & Validation & Additional models \\
\midrule
Read-aware scaling (used)
& $\sqrt{g_{m,i}/\sigma_{m,i}}$
& \textbf{0.897} & \textbf{0.893} \\
Without read-gain scaling
& $1/\sqrt{\sigma_{m,i}}$
& 0.886 & 0.877 \\
\bottomrule
\end{tabular}
\end{table}
 
\subsubsection{Token-only and joint frames}
\label{app:frames}
The token-only frame minimizes \autoref{eq:gpa} over paired token positions. Starting from this solution, the joint frame runs twelve additional Procrustes sweeps with equal weight on the token and
passage objectives. Passage states are constructed as described in \S\ref{app:data}. Both fits retain one orthogonal map per model. We use the joint frame by default.

\begin{table}[H]
\centering
\small
\caption{\textbf{Joint fitting improves token and passage alignment.}
Cosine similarity compares translated states with the receiver's
native states on held-out text, averaged over all 30 directed pairs.
Recovery is the mean next-token loss recovery on 125 held-out
documents. The joint frame improves recovery over the token-only
frame in every directed pair. The lowest-pair recovery for the
passage-only fit is not reported.}
\label{tab:app-frames}
\setlength{\tabcolsep}{6pt}
\begin{tabular}{@{}lrrrr@{}}
\toprule
Fitting states & Token cosine & Passage cosine & Recovery & Lowest pair \\
\midrule
Tokens only
& 0.48 & 0.60 & 0.888 & 0.721 \\
Tokens and passages (joint, used)
& \textbf{0.52} & 0.73 & \textbf{0.899} & \textbf{0.750} \\
Passages only
& 0.50 & \textbf{0.75} & 0.893 & -- \\
\bottomrule
\end{tabular}
\end{table}

\subsubsection{Fitting with no paired text}
\label{app:unpaired}

Each model reads a separate set of 1{,}500 documents, where no document is read by two models. We initialize the maps using each model's mean residual states for ten token strings shared across tokenizers. These strings provide lexical anchors but no paired contextual states.

At each refinement step, we sample minibatches of states, map them into the current frame, and estimate correspondences between models using entropic optimal transport \citep{NIPS2013_af21d0c9}. A minibatch is a small subset of residual states sampled from each model's fitting data for one alignment update.
These soft correspondences replace the known pairs in \autoref{eq:gpa}. 
We update running averages of the cross moments and apply Procrustes updates, following Wasserstein--Procrustes alignment \citep{pmlr-v89-grave19a}. We run 500 steps for each of
five initializations, varying the ten strings and sampled minibatches. 
We select the initialization with the lowest transport cost on held-out states, without using paired positions or next-token loss.

\begin{table}[H]
\centering
\small
\caption{\textbf{Translation without paired text approaches the
paired token-only frame.}
Recovery is averaged over all 30 directed pairs on 125 held-out
documents. Except for the paired reference, all methods receive
no paired contextual positions and fit token states only.
``Lowest pair'' is the weakest directed pair.
Initialization 2 is selected by held-out transport cost.}
\label{tab:unpaired}
\setlength{\tabcolsep}{6pt}
\begin{tabular}{@{}lrr@{}}
\toprule
Method & Recovery & Lowest pair \\
\midrule
Paired reference: \tool{}, token-only
& 0.888 & 0.721 \\
\midrule
\tool{}, no paired text, initialization 0
& 0.861 & 0.678 \\
\tool{}, no paired text, initialization 1
& 0.865 & 0.699 \\
\tool{}, no paired text, initialization 2 (selected)
& \textbf{0.865} & \textbf{0.701} \\
\tool{}, no paired text, initialization 3
& 0.864 & 0.697 \\
\tool{}, no paired text, initialization 4
& 0.864 & 0.701 \\
\midrule
VecMap & 0.821 & 0.630 \\
Wasserstein--Procrustes & 0.815 & 0.627 \\
Schnaus et al. & 0.779 & 0.576 \\
MUSE & 0.319 & $-0.085$ \\
Gromov--Wasserstein & 0.034 & $-0.086$ \\
Ten-string initialization alone & 0.050 & -- \\
\bottomrule
\end{tabular}
\end{table}

\paragraph{Why the unpaired frame uses token states only.}
Adding an equally weighted passage term reduces mean recovery to 0.709 across five initializations, compared with 0.861--0.865 for the token-only fitting approach. This is because the passage windows come from disjoint documents and have no known counterparts. Their fitting transport cost falls while the held-out cost rises, indicating that the approach overfits to the available windows (\autoref{tab:app-unpaired-cost}). Longer refinement and initialization from the converged token-only frame do not recover token-only performance (\autoref{tab:app-unpaired-variants}).

\begin{table}[H]
\centering
\small
\caption{\textbf{An unpaired passage objective overfits its fitting
windows.}
Results use initialization 1. Passage transport cost is the mean of one minus cosine under the optimal soft matching, where lower is better. The gap is held-out minus fitting cost.
The corresponding token-cost gap remains between 0.004 and 0.007.}
\label{tab:app-unpaired-cost}
\setlength{\tabcolsep}{6pt}
\begin{tabular}{@{}lrrr@{}}
\toprule
Fit & Fitting passage cost & Held-out passage cost & Gap \\
\midrule
Tokens only (used) & 0.777 & 0.796 & 0.019 \\
Tokens and passages, 500 steps & 0.721 & 0.840 & 0.119 \\
Tokens and passages, 700 steps & 0.681 & 0.807 & 0.126 \\
\bottomrule
\end{tabular}
\end{table}

\begin{table}[H]
\centering
\small
\caption{\textbf{Additional refinement does not close the recovery gap.}
All variants use initialization 1 and are evaluated over 30 directed
pairs on 125 held-out documents. Intervals, where available, are
95\% intervals over documents.}
\label{tab:app-unpaired-variants}
\setlength{\tabcolsep}{6pt}
\begin{tabular}{@{}lrr@{}}
\toprule
Fit with no paired text & Recovery & 95\% interval \\
\midrule
Tokens only, 500 steps (reported)
& \textbf{0.865} & -- \\
Passage weight set to zero, 300 steps
& 0.862 & 0.854--0.869 \\
Tokens and passages, 500 steps
& 0.779 & -- \\
Tokens and passages, continued to 700 steps
& 0.822 & 0.812--0.831 \\
Tokens and passages, 100 steps from the token-only solution
& 0.834 & 0.824--0.842 \\
\bottomrule
\end{tabular}
\end{table}

\subsubsection{Sensitivity to the themed passages}
\label{app:theme}

We enrich the passage-fitting corpus with documents about ghosts and hauntings so that one topic can be followed across different dictionary sizes. We test whether this enrichment affects translation by
removing all themed windows from the passage-fitting objective and refitting the joint frame. We separately test dictionary sensitivity by retaining only one tenth of the themed documents.

\begin{table}[H]
\centering
\small
\caption{\textbf{Removing the themed passages leaves translation
recovery unchanged.}
Mean recovery over 30 directed pairs on 125 held-out documents.
Intervals are 95\% intervals obtained by resampling documents.
Removing the themed passages changes no directed pair's recovery
by more than 0.001. Gemma~4 into Apertus is the weakest pair
across all three fits.}
\label{tab:app-theme-frame}
\setlength{\tabcolsep}{6pt}
\begin{tabular}{@{}lrrr@{}}
\toprule
Frame & Mean recovery & 95\% interval & Lowest pair \\
\midrule
Joint frame (default)
& 0.8988 & 0.8923--0.9048 & 0.750 \\
Joint frame, themed passages removed
& 0.8988 & 0.8924--0.9048 & 0.750 \\
Token-only frame
& 0.8883 & 0.8805--0.8953 & 0.722 \\
\bottomrule
\end{tabular}
\end{table}

\begin{table}[H]
\centering
\small
\caption{\textbf{Reducing the theme changes its feature coverage, while overall sharing remains similar.}
Both dictionaries contain 256 features with 16 active per state.
Shared features meet the activation-correlation criterion across
all six models. These counts use all passage windows instead of held-out documents only, and differ from the held-out counts reported elsewhere in the paper. Theme prevalence is reported in documents for the full set and windows for the reduced set.}
\label{tab:app-theme-dictionary}
\setlength{\tabcolsep}{5pt}
\begin{tabular}{@{}llrrrr@{}}
\toprule
Training set & Theme prevalence & Active features
& Shared features & FVE & Theme features \\
\midrule
Full set
& 17\% of documents & 256 & 250 & 0.37 & 12 \\
One tenth of themed documents
& 2.2\% of windows & 256 & 248 & 0.36 & 3 \\
\bottomrule
\end{tabular}
\end{table}

\subsection{Translation}
\label{app:translation}

\subsubsection{Floors and what the receiver keeps}
\label{app:floors}

Recovery is measured relative to the receiver's mean-state loss (recovery 0) and native-state loss (recovery 1). Replacing states with zeros produces higher loss than the mean-state baseline in
every receiver. Using zeros as the baseline would therefore increase the reported recovery.

\begin{table}[H]
\centering
\small
\caption{\textbf{Loss anchors and content controls.}
Losses are next-token losses in nats, the remaining columns report recovery relative to the mean-state baseline. Negative recovery means worse than the mean state. Evaluation uses 125 held-out documents, except for randomly initialized sources, which use 100.
``Token identity'' supplies the receiver's average state for each token. ``Other document'' translates states from an unrelated document. Random-source results average independently initialized Qwen3.5~9B and Granite~4.1~8B sources attached to the frame.}
\label{tab:app-floors}
\setlength{\tabcolsep}{4pt}
\begin{tabular}{@{}lrrrrrrr@{}}
\toprule
Receiver
& \shortstack{Native\\loss}
& \shortstack{Mean-state\\loss}
& \shortstack{Zero-state\\loss}
& \shortstack{Zero-state\\recovery}
& \shortstack{Token\\identity}
& \shortstack{Other\\document}
& \shortstack{Random\\source} \\
\midrule
Qwen3.5 9B
& 2.11 & 9.32 & 12.49 & $-0.44$ & 0.50 & $-0.64$ & 0.05 \\
Granite 4.1 8B
& 2.09 & 9.58 & 11.29 & $-0.23$ & 0.53 & $-0.63$ & 0.11 \\
OLMo 3 7B
& 2.25 & 9.27 & 9.90 & $-0.09$ & 0.45 & $-0.58$ & 0.05 \\
Ministral 3 8B
& 2.02 & 9.46 & 11.21 & $-0.24$ & 0.51 & $-0.66$ & 0.08 \\
Gemma 4 12B
& 2.15 & 9.01 & 12.78 & $-0.55$ & 0.55 & $-0.94$ & 0.11 \\
Apertus 8B
& 1.97 & 9.48 & 11.36 & $-0.25$ & 0.45 & $-0.67$ & 0.04 \\
\midrule
Mean
& 2.10 & 9.35 & 11.50 & $-0.30$ & 0.497 & $-0.69$ & 0.07 \\
\bottomrule
\end{tabular}
\end{table}

By default, we replace every position after the first that has a correspondence in all five source models. Positions without a correspondence retain the receiver's native state. The strict
variants instead fill those positions with the mean state or zeros.

\begin{table}[H]
\centering
\small
\caption{\textbf{Strict overwrite controls.}
Recovery is averaged over the five sources for each receiver (The overwritten fraction excludes the first document position).
The Gemma~4 strict runs differ from the default by 0.008. For the other receivers, changes are at most 0.001 at the reported precision.}
\label{tab:app-strict}
\setlength{\tabcolsep}{6pt}
\begin{tabular}{@{}lrrrr@{}}
\toprule
Receiver
& \shortstack{Fraction\\overwritten}
& Default
& \shortstack{Unpaired positions:\\mean state}
& \shortstack{Unpaired positions:\\zeros} \\
\midrule
Qwen3.5 9B
& 1.000 & 0.925 & 0.925 & 0.925 \\
Granite 4.1 8B
& 1.000 & 0.922 & 0.922 & 0.921 \\
OLMo 3 7B
& 1.000 & 0.885 & 0.885 & 0.885 \\
Ministral 3 8B
& 0.997 & 0.914 & 0.914 & 0.914 \\
Gemma 4 12B
& 0.997 & 0.903 & 0.911 & 0.911 \\
Apertus 8B
& 0.997 & 0.843 & 0.843 & 0.843 \\
\bottomrule
\end{tabular}
\end{table}

\subsubsection{All directed pairs}
\label{app:allpairs-sec}

The shared frame and separately fitted pairwise rotations both
recover 0.899 on average. Their largest difference on an individual
directed pair is 0.006.

\begingroup
\small
\setlength{\tabcolsep}{4pt}
\renewcommand{\arraystretch}{1.1}
\begin{longtable}{@{}lrrrrrrr@{}}
\caption{\textbf{Next-token recovery for every directed model pair.}
Rows identify the source and columns the receiver. Each entry is
recovery on 125 held-out documents after replacing the receiver's
mid-depth states with translated source states. Row and column
means summarize each model as source and receiver, respectively.
All activation-fitted comparisons use the same coordinate units.
Pairwise rotations use the same token and passage data as the
joint frame. Loss-trained stitches optimize the receiver's loss
on 1{,}500 additional documents.}
\label{tab:allpairs}\\
\toprule
Source / Receiver
& Qwen & Granite & OLMo & Ministral & Gemma & Apertus
& \shortstack{Mean as\\source} \\
\midrule
\endfirsthead

\multicolumn{8}{l}{\tablename~\thetable\ (continued)}\\
\toprule
Source / Receiver
& Qwen & Granite & OLMo & Ministral & Gemma & Apertus
& \shortstack{Mean as\\source} \\
\midrule
\endhead

\midrule
\multicolumn{8}{r}{Continued on next page}\\
\endfoot

\bottomrule
\endlastfoot

\multicolumn{8}{l}{
\textbf{(a) \tool{} joint frame: six maps}}\\*
\addlinespace
Qwen3.5 9B
& -- & 0.950 & 0.925 & 0.924 & 0.919 & 0.857 & 0.915 \\
Granite 4.1 8B
& 0.939 & -- & 0.916 & 0.902 & 0.898 & 0.821 & 0.895 \\
OLMo 3 7B
& 0.938 & 0.954 & -- & 0.908 & 0.881 & 0.866 & 0.909 \\
Ministral 3 8B
& 0.942 & 0.927 & 0.918 & -- & 0.917 & 0.923 & 0.925 \\
Gemma 4 12B
& 0.880 & 0.857 & 0.787 & 0.865 & -- & 0.750 & 0.828 \\
Apertus 8B
& 0.925 & 0.919 & 0.881 & 0.972 & 0.899 & -- & 0.919 \\
Mean as receiver
& 0.925 & 0.922 & 0.885 & 0.914 & 0.903 & 0.843
& \textbf{0.899} \\

\addlinespace[8pt]
\multicolumn{8}{l}{
\textbf{(b) Pairwise rotations: fifteen fitted rotations}}\\*
\addlinespace
Qwen3.5 9B
& -- & 0.951 & 0.927 & 0.925 & 0.921 & 0.857 & 0.916 \\
Granite 4.1 8B
& 0.938 & -- & 0.919 & 0.903 & 0.899 & 0.821 & 0.896 \\
OLMo 3 7B
& 0.936 & 0.955 & -- & 0.909 & 0.878 & 0.868 & 0.909 \\
Ministral 3 8B
& 0.943 & 0.928 & 0.918 & -- & 0.918 & 0.924 & 0.926 \\
Gemma 4 12B
& 0.882 & 0.857 & 0.782 & 0.866 & -- & 0.747 & 0.827 \\
Apertus 8B
& 0.926 & 0.919 & 0.879 & 0.973 & 0.901 & -- & 0.919 \\
Mean as receiver
& 0.925 & 0.922 & 0.885 & 0.915 & 0.903 & 0.843
& \textbf{0.899} \\

\addlinespace[8pt]
\multicolumn{8}{l}{
\textbf{(c) Token-and-passage ridge: thirty directed maps}}\\*
\addlinespace
Qwen3.5 9B
& -- & 0.950 & 0.940 & 0.923 & 0.946 & 0.837 & 0.919 \\
Granite 4.1 8B
& 0.947 & -- & 0.940 & 0.906 & 0.926 & 0.811 & 0.906 \\
OLMo 3 7B
& 0.953 & 0.959 & -- & 0.913 & 0.922 & 0.858 & 0.921 \\
Ministral 3 8B
& 0.940 & 0.923 & 0.918 & -- & 0.943 & 0.895 & 0.924 \\
Gemma 4 12B
& 0.891 & 0.865 & 0.828 & 0.872 & -- & 0.754 & 0.842 \\
Apertus 8B
& 0.942 & 0.924 & 0.931 & 0.977 & 0.939 & -- & 0.943 \\
Mean as receiver
& 0.934 & 0.924 & 0.911 & 0.918 & 0.935 & 0.831
& \textbf{0.909} \\

\addlinespace[8pt]
\multicolumn{8}{l}{
\textbf{(d) Token-only ridge: thirty directed maps}}\\*
\addlinespace
Qwen3.5 9B
& -- & 0.910 & 0.882 & 0.917 & 0.925 & 0.778 & 0.882 \\
Granite 4.1 8B
& 0.934 & -- & 0.877 & 0.866 & 0.918 & 0.759 & 0.871 \\
OLMo 3 7B
& 0.945 & 0.919 & -- & 0.905 & 0.899 & 0.802 & 0.894 \\
Ministral 3 8B
& 0.932 & 0.881 & 0.856 & -- & 0.918 & 0.832 & 0.884 \\
Gemma 4 12B
& 0.829 & 0.859 & 0.759 & 0.814 & -- & 0.568 & 0.766 \\
Apertus 8B
& 0.928 & 0.864 & 0.918 & 0.965 & 0.900 & -- & 0.915 \\
Mean as receiver
& 0.914 & 0.887 & 0.858 & 0.894 & 0.912 & 0.748
& \textbf{0.869} \\

\addlinespace[8pt]
\multicolumn{8}{l}{
\textbf{(e) Loss-trained stitches: thirty directed maps}}\\*
\addlinespace
Qwen3.5 9B
& -- & 0.941 & 0.959 & 0.931 & 0.969 & 0.859 & 0.932 \\
Granite 4.1 8B
& 0.945 & -- & 0.956 & 0.901 & 0.940 & 0.836 & 0.916 \\
OLMo 3 7B
& 0.965 & 0.954 & -- & 0.927 & 0.946 & 0.865 & 0.931 \\
Ministral 3 8B
& 0.951 & 0.922 & 0.937 & -- & 0.968 & 0.890 & 0.934 \\
Gemma 4 12B
& 0.920 & 0.884 & 0.887 & 0.891 & -- & 0.821 & 0.880 \\
Apertus 8B
& 0.943 & 0.923 & 0.952 & 0.977 & 0.957 & -- & 0.951 \\
Mean as receiver
& 0.945 & 0.925 & 0.938 & 0.925 & 0.956 & 0.854
& \textbf{0.924} \\

\end{longtable}
\endgroup

\subsubsection{Round-trip translation and map geometry}
\label{app:roundtrip}

For reconstruction, we translate a state along $A \to B \to A$ and compare the returned state with the original. Across the 20 directed equal-width pairs, \tool{} returns the original state up to numerical precision. Round trips through independently fitted token-only ridge maps or loss-trained stitches retain 48\% of the original state's variance.

For prediction, we translate once more, following $A \to B \to A \to B$, and continue generation in $B$. This permits a direct comparison with the original $A \to B$ translation using the same receiver and recovery baseline.

\begin{table}[H]
\centering
\small
\caption{\textbf{Repeated translation preserves recovery through the shared frame.}
Mean recovery over all 30 directed pairs on 125 held-out documents.
The return leg uses the reverse translation supplied by each method: transposed rotations or independently fitted reverse ridge maps and stitches. \tool{} recovery is unchanged at the
reported precision, exact state reconstruction is guaranteed only for the equal-width case described above.}
\label{tab:app-map-summary}
\setlength{\tabcolsep}{6pt}
\begin{tabular}{@{}lrrr@{}}
\toprule
Map & Fitted maps
& $A \to B$
& $A \to B \to A \to B$ \\
\midrule
\tool{}
& 6 & 0.899 & 0.899 \\
Pairwise rotations
& 15 & 0.899 & 0.899 \\
Token-and-passage ridge
& 30 & 0.909 & 0.870 \\
Token-only ridge
& 30 & 0.869 & 0.759 \\
Loss-trained stitch
& 30 & 0.924 & 0.829 \\
\bottomrule
\end{tabular}
\end{table}

\begin{table}[H]
\centering
\small
\caption{\textbf{General linear maps reshape residual-state geometry.}
Geometry is measured in unit-scaled coordinates.
Neighbor retention is the fraction of each state's ten nearest neighbors retained after the mapping. Stretch is the ratio between the largest to smallest singular value. Square orthogonal maps preserve distances and angles exactly, but translation through a narrower receiver can still discard directions.}
\label{tab:app-map-geometry}
\setlength{\tabcolsep}{6pt}
\begin{tabular}{@{}lrr@{}}
\toprule
Map & Neighbor retention & Stretch \\
\midrule
\tool{} & 1.00 & 1 \\
Pairwise rotations & 1.00 & 1 \\
Token-and-passage ridge & 0.67 & 32 \\
Token-only ridge & 0.61 & 66 \\
Loss-trained stitch & 0.64 & 37 \\
\bottomrule
\end{tabular}
\end{table}

\subsubsection{Attaching models after the fit}
\label{app:attach}

We first fit the frame on five core models, freeze their maps, and attach the sixth by fitting only its map. We then attach fourteen additional models to the frozen six-model frame using the same 125 fitting documents. The existing maps remain unchanged.

\begin{table}[H]
\centering
\small
\caption{\textbf{Attaching a left-out model closely matches joint fitting.}
Each value averages recovery over the model's five partners.
``Attached'' fits the model's map after freezing the five-model frame, while ``joint'' includes it in the original six-model fit.
Evaluation uses 125 held-out documents.}
\label{tab:app-translation-loo}
\setlength{\tabcolsep}{6pt}
\begin{tabular}{@{}lrrrr@{}}
\toprule
& \multicolumn{2}{c}{As source}
& \multicolumn{2}{c}{As receiver} \\
\cmidrule(lr){2-3}\cmidrule(l){4-5}
Model & Attached & Joint & Attached & Joint \\
\midrule
Qwen3.5 9B
& 0.915 & 0.915 & 0.925 & 0.925 \\
Granite 4.1 8B
& 0.894 & 0.895 & 0.921 & 0.922 \\
OLMo 3 7B
& 0.909 & 0.909 & 0.884 & 0.885 \\
Ministral 3 8B
& 0.925 & 0.925 & 0.914 & 0.914 \\
Gemma 4 12B
& 0.827 & 0.828 & 0.903 & 0.903 \\
Apertus 8B
& 0.922 & 0.919 & 0.842 & 0.843 \\
\midrule
Mean
& 0.899 & 0.899 & 0.898 & 0.899 \\
\bottomrule
\end{tabular}
\end{table}

\begin{table}[H]
\centering
\small
\caption{\textbf{The frozen frame supports fourteen additional models.}
Source and receiver recovery are averaged against the six core models on 125 held-out documents. ``Pooled six'' uses the average of the six core models' states in the frame, rescaled to the mean
norm of its constituents before writing into the receiver. ``Shared'' is the percentage of the frozen SAE's 507 active features whose activations correlate at $r \geq 0.7$ with every
core model. Pooling is evaluated on twelve models; dashes indicate
unevaluated conditions.}
\label{tab:attached-models}
\setlength{\tabcolsep}{3pt}
\begin{tabular}{@{}llrrrrrr@{}}
\toprule
Model & Developer & Blocks & Width
& \shortstack{As\\source}
& \shortstack{As\\receiver}
& \shortstack{Pooled\\six}
& \shortstack{Shared\\(\%)} \\
\midrule
SmolLM2 135M
& Hugging Face & 30 & 576
& 0.808 & 0.864 & 0.919 & 37.5 \\
Llama 3.2 1B
& Meta & 16 & 2{,}048
& 0.903 & 0.894 & 0.966 & 86.6 \\
SmolLM3 3B
& Hugging Face & 36 & 2{,}048
& 0.916 & 0.945 & 0.973 & 90.7 \\
Llama 3.1 8B
& Meta & 32 & 4{,}096
& 0.929 & 0.880 & 0.940 & 91.5 \\
Llama 3.1 8B Instruct
& Meta & 32 & 4{,}096
& 0.927 & 0.884 & 0.948 & 90.9 \\
OLMo 3 7B Think
& AI2 & 32 & 4{,}096
& 0.911 & 0.882 & 0.952 & 92.5 \\
Ministral 3 8B Reasoning
& Mistral & 34 & 4{,}096
& 0.929 & 0.943 & 0.968 & 94.7 \\
Falcon3 10B
& TII & 40 & 3{,}072
& 0.877 & 0.909 & 0.935 & 90.7 \\
Phi-4 14B
& Microsoft & 40 & 5{,}120
& 0.923 & 0.929 & 0.970 & 93.3 \\
Ministral 3 14B
& Mistral & 40 & 5{,}120
& 0.937 & 0.897 & 0.934 & 93.7 \\
Mistral Small 3.1 24B
& Mistral & 40 & 5{,}120
& 0.937 & 0.900 & 0.930 & 90.9 \\
OLMo 3 32B
& AI2 & 64 & 5{,}120
& 0.913 & 0.796 & 0.863 & 79.1 \\
Llama 3.1 70B
& Meta & 80 & 8{,}192
& 0.920 & 0.829 & -- & 85.0 \\
Qwen2.5 72B
& Qwen & 80 & 8{,}192
& 0.872 & 0.859 & -- & 71.6 \\
\midrule
Mean
& & & & \textbf{0.907} & \textbf{0.887}
& \textbf{0.941} & \textbf{84.9} \\
Models evaluated
& & & & 14 & 14 & 12 & 14 \\
\bottomrule
\end{tabular}
\end{table}

The pooled state is constructed without using the receiving model.
Across the twelve models evaluated, it recovers 0.941 on average against 0.894 for single-source translation on the identical subset.

\subsubsection{Representation similarity measures}
\label{app:metrics}

We compare linear centered kernel alignment (CKA) and canonical correlation on paired mid-depth states. These measures quantify representational agreement without testing whether a receiver can
compute from the compared states. Raw CKA is particularly sensitive to coordinate scale: pairs involving Apertus score 0.01--0.02, while their recovery through the shared frame ranges from
approximately 0.75 to 0.92. Applying our coordinate scaling raises their CKA to 0.32--0.42.

\begin{table}[H]
\centering
\small
\caption{\textbf{Similarity scores depend on coordinate scaling and the comparison metric.}
Results use approximately 47{,}000 held-out token positions per pair. ``Scaled CKA'' applies the unit rule from \S\ref{app:units}.
CCA columns report mean canonical correlation and its variance-weighted counterpart. Frame cosine compares normalized, aligned token states. These results use the token-only frame, rather than the default joint frame. Shuffling pairs positions at random.}
\label{tab:app-metrics}
\setlength{\tabcolsep}{5pt}
\begin{tabular}{@{}lrrrrr@{}}
\toprule
Model pair
& \shortstack{Raw\\CKA}
& \shortstack{Scaled\\CKA}
& \shortstack{Mean\\CCA}
& \shortstack{Weighted\\CCA}
& \shortstack{Frame\\cosine} \\
\midrule
Qwen3.5 -- Granite 4.1
& 0.75 & 0.65 & 0.40 & 0.65 & 0.47 \\
Qwen3.5 -- OLMo 3
& 0.71 & 0.56 & 0.49 & 0.71 & 0.53 \\
Qwen3.5 -- Ministral 3
& 0.76 & 0.72 & 0.49 & 0.72 & 0.54 \\
Qwen3.5 -- Apertus
& 0.02 & 0.41 & 0.43 & 0.67 & 0.49 \\
Qwen3.5 -- Gemma 4
& 0.33 & 0.62 & 0.32 & 0.56 & 0.49 \\
Granite 4.1 -- OLMo 3
& 0.65 & 0.49 & 0.40 & 0.64 & 0.48 \\
Granite 4.1 -- Ministral 3
& 0.70 & 0.65 & 0.38 & 0.62 & 0.48 \\
Granite 4.1 -- Apertus
& 0.01 & 0.37 & 0.35 & 0.60 & 0.44 \\
Granite 4.1 -- Gemma 4
& 0.28 & 0.59 & 0.24 & 0.46 & 0.46 \\
OLMo 3 -- Ministral 3
& 0.64 & 0.55 & 0.46 & 0.68 & 0.53 \\
OLMo 3 -- Apertus
& 0.01 & 0.32 & 0.45 & 0.68 & 0.53 \\
OLMo 3 -- Gemma 4
& 0.29 & 0.44 & 0.27 & 0.50 & 0.44 \\
Ministral 3 -- Apertus
& 0.01 & 0.42 & 0.45 & 0.68 & 0.52 \\
Ministral 3 -- Gemma 4
& 0.32 & 0.63 & 0.32 & 0.57 & 0.49 \\
Apertus -- Gemma 4
& 0.01 & 0.32 & 0.24 & 0.31 & 0.41 \\
\midrule
Mean over 15 pairs
& 0.37 & 0.52 & 0.38 & 0.60 & 0.49 \\
Shuffled pairing
& 0.01 & 0.05 & 0.00 & 0.00 & 0.00 \\
\bottomrule
\end{tabular}
\end{table}

Across the 30 directed pairs, the Spearman correlation between CKA and recovery under the frame fitted without paired text is 0.42 for raw CKA and 0.36 for scaled CKA. These associations provide partial information about transfer, while direct replacement evaluates whether the receiver can use the translated states.

\subsubsection{Reproducing two existing negative results in literature}
\label{app:negative}

Here we examine two evaluation protocols on our six models: alignment of pooled, dimension-reduced states, and direct readout through the receiver's output head. All comparisons in this subsection use token-only alignment rather than the default joint token-and-passage frame.

\paragraph{Pooled and reduced states.}
Following the document-level alignment protocol of
\citet{anthonio2026architecturessharedspacecrossmodel}, we compare fits using document means, dimensionality reduction, and raw coordinate units. Document retrieval remains high even
for maps that recover very little next-token function.

\begin{table}[H]
\centering
\small
\caption{\textbf{High document retrieval does not establish token-level functional transfer.}
Retrieval identifies the corresponding document among 125
held-out documents (chance 0.008). Cosine compares aligned document representations. Within each cell, values are shared-frame / pairwise / reference-model alignment.
Reference-model alignment fits maps into one fixed model.
Fits use 125 training documents and are evaluated over 30 directed pairs. ``Scaled'' uses our coordinate unit rule.}
\label{tab:app-retrieval-protocols}
\setlength{\tabcolsep}{4pt}
\begin{tabular}{@{}lllcc@{}}
\toprule
Fitting states & Width & Units
& Retrieval & Cosine \\
\midrule
Tokens & Full & Scaled
& 0.994 / 0.995 / 0.994 & 0.571 / 0.572 / 0.558 \\
Tokens & Full & Raw
& 0.998 / 0.998 / 1.000 & 0.531 / 0.548 / 0.536 \\
Tokens & 100 PCs & Scaled
& 0.920 / 0.927 / 0.917 & 0.438 / 0.440 / 0.436 \\
Tokens & 100 PCs & Raw
& 0.965 / 0.969 / 0.971 & 0.423 / 0.433 / 0.429 \\
Document means & Full & Scaled
& 0.968 / 0.972 / 0.966 & 0.114 / 0.113 / 0.113 \\
Document means & Full & Raw
& 0.991 / 0.992 / 0.991 & 0.127 / 0.128 / 0.127 \\
Document means & 100 PCs & Scaled
& 0.987 / 0.986 / 0.987 & 0.294 / 0.295 / 0.294 \\
Document means & 100 PCs & Raw
& 0.989 / 0.989 / 0.990 & 0.279 / 0.281 / 0.280 \\
\bottomrule
\end{tabular}
\end{table}

\begin{table}[H]
\centering
\small
\caption{\textbf{Applying these maps to token states reveals
differences hidden by retrieval.}
Mean next-token recovery over 30 directed pairs.
The final column restores the receiver's norm.
Dashes indicate unreported conditions.
Values are transcribed from the experiment logs.}
\label{tab:app-protocol-recovery}
\setlength{\tabcolsep}{6pt}
\begin{tabular}{@{}lrr@{}}
\toprule
Alignment protocol
& Recovery
& \shortstack{Receiver's\\norm restored} \\
\midrule
Shared frame, token positions
& 0.888 & -- \\
Pairwise rotations, token positions
& 0.888 & -- \\
Reference-model alignment, token positions
& 0.884 & -- \\
Token positions, raw units
& 0.47 & 0.81 \\
Token positions, 100 principal components
& 0.54 & -- \\
Document means, 100 principal components, raw units
& 0.08 & 0.32 \\
\bottomrule
\end{tabular}
\end{table}

\paragraph{Readout through the output head.}
Gorbett and Jana study alignment that decodes source states through a receiver's output head
\citep{gorbett2026ventriloquistllmslinearalignment}.
We compare cross-model linear readouts with the same procedure applied within each receiver. At our mid-depth blocks, recovery is 0.61 across models and 0.63 within models. This supports that limited
mid-depth readout also occurs without crossing models. Continuing through the receiver's upper blocks instead recovers 0.888 from the translated states.

\begin{table}[H]
\centering
\small
\caption{\textbf{Linear output-head readout improves toward the final layers within and across models.}
Each readout maps the indicated hidden state linearly to the receiver's last-layer state before applying its output head. Cross-model results average 30 directed pairs; within-model
results average the six receivers. Readouts are fitted using all available fitting positions.}
\label{tab:app-readout-depth}
\setlength{\tabcolsep}{6pt}
\begin{tabular}{@{}lrr@{}}
\toprule
Source depth & Cross-model recovery & Within-model recovery \\
\midrule
One quarter & 0.54 & 0.56 \\
One half & 0.60 & 0.62 \\
Selected mid-depth block & 0.61 & 0.63 \\
Three quarters & 0.74 & 0.79 \\
Next-to-last block & 0.85 & 0.97 \\
Last block & 0.85 & -- \\
\bottomrule
\end{tabular}
\end{table}

\begin{table}[H]
\centering
\small
\caption{\textbf{The receiver's remaining blocks make use of
translated mid-depth states.}
Direct readout applies the receiver's output head to the translated mid-depth state. Continuation instead passes that state through the receiver's remaining blocks.
The ridge comparison is available for 28 directed pairs.}
\label{tab:app-readout-continuation}
\setlength{\tabcolsep}{6pt}
\begin{tabular}{@{}llrr@{}}
\toprule
Translation & Receiver computation & Recovery & Pairs \\
\midrule
\tool{} & Output head only & $-0.65$ & 30 \\
Ridge & Output head only & $-0.45$ & 28 \\
\tool{} & Remaining blocks and output head & 0.888 & 30 \\
Ridge & Remaining blocks and output head & 0.878 & 28 \\
\bottomrule
\end{tabular}
\end{table}

\subsubsection{Transfer across text domains and alignment controls}
\label{app:domains}
\label{app:distribution}

We evaluate the English-web-text frame without refitting on Python code and two sets of arXiv abstracts. These experiments use the token-only frame, whose web-text recovery is 0.888 rather than
the default joint frame's 0.899.

\begin{table}[H]
\centering
\small
\caption{\textbf{The web-fitted frame transfers to other text domains.}
Recoveries average all 30 directed pairs. Pooling combines the other five core models for each receiver. Token identity supplies the receiver's average state for its current token.}
\label{tab:app-domains-recovery}
\setlength{\tabcolsep}{6pt}
\begin{tabular}{@{}lrrrr@{}}
\toprule
Evaluation text & Documents
& \shortstack{Single\\source}
& \shortstack{Five sources\\pooled}
& \shortstack{Token\\identity} \\
\midrule
FineWeb-Edu, held out
& 125 & 0.888 & 0.930 & 0.497 \\
Python code
& 125 & 0.748 & 0.859 & 0.256 \\
arXiv abstracts, 2019
& 500 & 0.850 & 0.910 & 0.380 \\
arXiv abstracts, October 2026
& 500 & 0.838 & 0.902 & 0.340 \\
\bottomrule
\end{tabular}
\end{table}

\begin{table}[H]
\centering
\small
\caption{\textbf{State similarity across evaluation domains.}
Mean cosine at paired token positions over 30 directed pairs.
``Random source'' replaces the source with a randomly initialized copy. ``Token identity'' compares the receiver's native state with its average state for the current token.}
\label{tab:app-domains-cosine}
\setlength{\tabcolsep}{6pt}
\begin{tabular}{@{}lrrr@{}}
\toprule
Evaluation text
& Translated states
& Random source
& Token identity \\
\midrule
FineWeb-Edu, held out
& 0.487 & 0.023 & 0.210 \\
Python code
& 0.313 & 0.006 & 0.347 \\
arXiv abstracts, 2019
& 0.457 & 0.018 & 0.394 \\
arXiv abstracts, October 2026
& 0.450 & 0.015 & 0.414 \\
\bottomrule
\end{tabular}
\end{table}

Recovery on October 2026 abstracts is 0.012 below that on 2019 abstracts (95\% interval: 0.005--0.021). This demonstrates performance on text that cannot be contained within the model's training distribution. Adding 125 Python files to the 125 web fitting documents raises code recovery from approximately 0.75 to 0.85 while leaving web-text recovery unchanged.

\begin{table}[H]
\centering
\small
\caption{\textbf{Held-out alignment exceeds lexical and random controls.}
Cosines compare normalized states using token-only frames.
Intervals are 95\% intervals from resampling documents.
The 125 web evaluation documents share no 8-gram with the 125 fitting documents. Fitting-set scores are reported where available, dashes indicate unreported values.
Related-model comparisons use separately fitted alignments.}
\label{tab:app-cosine-controls}
\setlength{\tabcolsep}{5pt}
\begin{tabular}{@{}lrrr@{}}
\toprule
Condition
& \shortstack{Held-out\\cosine}
& 95\% interval
& \shortstack{Fitting-set\\cosine} \\
\midrule
\tool{}, 30 directed pairs
& 0.487 & 0.481--0.493 & 0.616 \\
Pairwise rotations
& 0.488 & 0.482--0.494 & -- \\

\addlinespace
\multicolumn{4}{l}{\textit{Random and mismatched controls}} \\
\addlinespace
Pairings scrambled before fitting
& 0.000 & -- & 0.19 \\
Randomly initialized source
& 0.023 & 0.022--0.024 & 0.27 \\
Both models randomly initialized
& 0.014 & 0.013--0.014 & 0.25 \\
Same position index, another document
& 0.006 & 0.005--0.007 & -- \\
Another position, same document
& 0.049 & 0.047--0.051 & -- \\

\addlinespace
\multicolumn{4}{l}{\textit{Token identity and contextual signal}} \\
\addlinespace
Receiver's average state for the token
& 0.236 & 0.230--0.241 & -- \\
Source's average state for the token, translated
& 0.208 & 0.203--0.212 & -- \\
Same token in another document
& 0.116 & 0.113--0.118 & -- \\
Token averages removed from both models
& 0.448 & 0.442--0.453 & -- \\

\addlinespace
\multicolumn{4}{l}{\textit{Related models and independent seeds}} \\
\addlinespace
Ministral 3 8B and its instruct release
& 0.948 & 0.945--0.951 & -- \\
OLMo 3 7B and its instruct release
& 0.795 & 0.791--0.799 & -- \\
Two GPT-2 medium seeds
& 0.784 & 0.779--0.787 & -- \\
Pythia 410M seeds, range over three pairs
& 0.70--0.71 & -- & -- \\
Pythia 410M and GPT-2 medium
& 0.68 & 0.67--0.69 & -- \\
\bottomrule
\end{tabular}
\end{table}

\subsubsection{A rotation fitted to facts: Plato's Key}
\label{app:platoskey}

We reimplement the factual key-swapping experiment described by \citet{cheng2026platoskey}. A key is the residual state at the last subject token. The source's translated key replaces the receiver's key for a different subject in the same relation. A swap succeeds when the receiver's next token is the first token of the source fact's answer. A self-swap uses the receiver's own
key for the source fact and provides a within-model reference.

Our facts and templates differ from the unreleased originals, so this is an independent reimplementation. We evaluate seven reported model pairs and all 30 directed pairs of our core models. Unlike the fact-fitted maps, the \tool{} alignment is fitted on web documents rather than factual keys.

\begin{table}[H]
\centering
\small
\caption{\textbf{Factual key-swap protocol.}
Templates, relations, and subject splits are fixed before
evaluating swaps.}
\label{tab:app-plato-protocol}
\setlength{\tabcolsep}{5pt}
\begin{tabular}{@{}p{0.18\linewidth}p{0.77\linewidth}@{}}
\toprule
Component & Procedure \\
\midrule
Facts
& CounterFact \citep{meng2022locating}. For each relation,
select the template answered correctly most often by
Llama~3.1~8B and Gemma~2~9B on 60 subjects.
Retain the 16 highest-scoring relations having at least 200 subjects and four distinct answers, yielding 10{,}854 facts. \\[3pt]

Splits
& Assign subjects to fitting, validation, and test splits by a hash, in proportions 60/20/20. A model knows a fact when its top next token matches the answer's first token. \\[3pt]

Keys
& Read the residual state at the subject's last token, located by character offsets. \\[3pt]

Fact-fitted rotation
& Center keys on their fitting means. Fit orthogonal Procrustes with one scale $\|Y\|_F/\|X\|_F$ on up to 5{,}000 fitting facts known to both models. \\[3pt]

Swaps
& Source and recipient facts share a relation and split, are known to both models, and have different answer tokens. Use at most 400 validation and 1{,}500 test swaps. \\[3pt]

Depth selection
& For reported pairs, search combinations of source and receiver depths from 0.10 to 0.55 in increments of 0.05. Score baselines at the rotation-selected layers.
For core pairs, evaluate half-depth blocks and search matched depth fractions on validation swaps. \\[3pt]

Ridge variants
& Select regularization by validation $R^2$, using
$\lambda$ from $10^{-3}$ to $10$ times $\mathrm{tr}(C)/d$.
Rescaled ridge matches the receiver's validation spread.
Recoloured ridge matches variance along receiver principal directions, with scaling factors capped at 10. \\[3pt]

Whitened rotation
& Regularize covariances by $0.1\,\mathrm{tr}(C)/d$ before whitening and rotation. \\[3pt]

\tool{}
& Use the unchanged joint frame at half depth. At other
depths, refit token-only frames on the 125 web fitting
documents; passage states are available only at half depth.
Select depth using validation swaps. \\[3pt]

Significance
& Exact McNemar tests on paired test-swap outcomes. \\
\bottomrule
\end{tabular}
\end{table}

\paragraph{Reported-pair replication.}
Our rotation averages 0.418 swap success across the seven reported pairs, compared with 0.40 in the report. Differences in self-swap performance show that the fact and template choices also affect the comparison.

\begin{table}[H]
\centering
\small
\caption{\textbf{Reimplementation on seven reported pairs.}
``Facts / swaps'' gives fitting facts and test swaps.
Blocks are source and receiver blocks selected by validation.
Reported values are read from the report's figure labels.
Self-swap is a reference rather than a guaranteed upper bound.}
\label{tab:app-plato-reported}
\setlength{\tabcolsep}{4pt}
\begin{tabular}{@{}llrrrr@{}}
\toprule
Source $\to$ receiver
& Facts / swaps
& Blocks
& \shortstack{Reported\\self / rotation}
& Self
& Rotation \\
\midrule
Gemma 2 9B $\to$ Llama 3.1 8B
& 3{,}805 / 1{,}346 & 23, 6 & 0.51 / 0.41 & 0.612 & 0.539 \\
Llama 3.1 8B $\to$ Falcon3 7B
& 2{,}942 / 1{,}037 & 18, 6 & 0.55 / 0.41 & 0.579 & 0.482 \\
Llama 3.1 8B $\to$ Gemma 2 9B
& 3{,}805 / 1{,}346 & 16, 13 & 0.56 / 0.40 & 0.579 & 0.562 \\
Llama 3.1 8B $\to$ Qwen2.5 7B
& 2{,}941 / 1{,}027 & 18, 13 & 0.57 / 0.35 & 0.428 & 0.211 \\
Gemma 2 9B $\to$ Qwen2.5 7B
& 2{,}888 / 1{,}031 & 23, 14 & 0.59 / 0.43 & 0.414 & 0.244 \\
Qwen2.5 7B $\to$ Qwen2.5 1.5B
& 2{,}435 / 825 & 13, 7 & 0.63 / 0.39 & 0.452 & 0.461 \\
Qwen2.5 1.5B $\to$ Qwen2.5 7B
& 2{,}435 / 825 & 8, 7 & 0.65 / 0.43 & 0.524 & 0.427 \\
\midrule
Mean
& & & 0.58 / 0.40 & 0.513 & 0.418 \\
\bottomrule
\end{tabular}
\end{table}

\begin{table}[H]
\centering
\small
\caption{\textbf{Map comparisons on the reported pairs.}
All maps use the rotation-selected blocks.
Arrows indicate significantly higher or lower swap success than the rotation under an exact McNemar test ($p<0.05$). ``Shuffled'' fits a rotation to randomly paired factual keys.}
\label{tab:app-plato-reported-maps}
\setlength{\tabcolsep}{3pt}
\begin{tabular}{@{}lrrrrrr@{}}
\toprule
Source $\to$ receiver
& Rotation & Ridge
& \shortstack{Rescaled\\ridge}
& \shortstack{Recoloured\\ridge}
& \shortstack{Whitened\\rotation}
& Shuffled \\
\midrule
Gemma 2 9B $\to$ Llama 3.1 8B
& 0.539 & $0.495\downarrow$ & $0.571\uparrow$
& $0.558\uparrow$ & 0.533 & 0.020 \\
Llama 3.1 8B $\to$ Falcon3 7B
& 0.482 & 0.458 & 0.466
& 0.474 & $0.346\downarrow$ & 0.039 \\
Llama 3.1 8B $\to$ Gemma 2 9B
& 0.562 & $0.536\downarrow$ & 0.577
& 0.556 & $0.537\downarrow$ & 0.033 \\
Llama 3.1 8B $\to$ Qwen2.5 7B
& 0.211 & $0.140\downarrow$ & $0.102\downarrow$
& $0.086\downarrow$ & $0.039\downarrow$ & 0.017 \\
Gemma 2 9B $\to$ Qwen2.5 7B
& 0.244 & $0.295\uparrow$ & $0.161\downarrow$
& $0.113\downarrow$ & $0.035\downarrow$ & 0.012 \\
Qwen2.5 7B $\to$ Qwen2.5 1.5B
& 0.461 & $0.388\downarrow$ & $0.392\downarrow$
& $0.389\downarrow$ & $0.432\downarrow$ & 0.036 \\
Qwen2.5 1.5B $\to$ Qwen2.5 7B
& 0.427 & $0.279\downarrow$ & $0.293\downarrow$
& $0.321\downarrow$ & $0.344\downarrow$ & 0.013 \\
\midrule
Mean
& 0.418 & 0.370 & 0.366 & 0.357 & 0.324 & 0.024 \\
\bottomrule
\end{tabular}
\end{table}

\paragraph{Depth and fitting distribution affect the comparison.}
At the core models' half-depth blocks, the joint frame reaches 0.276 swap success, compared with 0.221 for the fact-fitted rotation. When each method selects its depth on validation swaps, the token-only frame reaches 0.288 and the fact-fitted rotation 0.286, with thirteen significantly better pairs in each direction. The depth-selected comparison uses token-only frames, not the
default joint frame. The act-fitted rescaled ridge reaches 0.316 at half depth, exceeding both rotations on this task.

\begin{table}[H]
\centering
\small
\caption{\textbf{Factual-swap performance at fixed and selected depths.}
The first block uses the paper's half-depth blocks.
The second selects depth separately for each method using validation swaps. ``Relative self-swap'' averages each pair's success divided by its self-swap reference at the selected blocks.
Fixed-depth comparisons count differences exceeding 0.02; selected-depth comparisons use exact McNemar tests ($p<0.05$).}
\label{tab:app-plato-six}
\setlength{\tabcolsep}{5pt}
\begin{tabular}{@{}lccc@{}}
\toprule
Method or comparison
& All 30 pairs
& \shortstack{Granite source\\(5 pairs)}
& \shortstack{Other sources\\(25 pairs)} \\
\midrule
\multicolumn{4}{l}{\textit{Fixed half-depth blocks}} \\
\addlinespace
Self-swap
& 0.394 & 0.386 & 0.395 \\
Fact-fitted rotation
& 0.221 & 0.036 & 0.258 \\
Fact-fitted ridge
& 0.313 & 0.319 & 0.311 \\
Fact-fitted rescaled ridge
& 0.316 & 0.321 & 0.315 \\
\tool{}, joint frame
& 0.276 & 0.305 & 0.270 \\
\tool{} vs.\ rotation: better / within 0.02 / worse
& 18 / 3 / 9 & 5 / 0 / 0 & 13 / 3 / 9 \\

\addlinespace
\multicolumn{4}{l}{\textit{Each method at its validation-selected depth}} \\
\addlinespace
Fact-fitted rotation
& 0.286 & 0.052 & 0.333 \\
Relative self-swap
& 0.62 & 0.11 & 0.72 \\
\tool{}, token-only refits
& 0.288 & 0.228 & 0.300 \\
Relative self-swap
& 0.60 & 0.53 & 0.61 \\
\tool{} vs.\ rotation: better / not significant / worse
& 13 / 4 / 13 & 5 / 0 / 0 & 8 / 4 / 13 \\
\bottomrule
\end{tabular}
\end{table}

\paragraph{Transfer beyond the fitting task.}
The fact-fitted rotation recovers 0.041 of the whole-document loss gap across our core pairs, while the web-fitted joint frame recovers 0.899. Our joint frame supports factual swaps without fitting to factual keys, while the fact-fitted rotation recovers 0.041 of the whole-document loss gap across our core pairs. These results demonstrate that strong performance on the task used to fit
an alignment does not guarantee transfer to other computations.

\begin{table}[H]
\centering
\small
\caption{\textbf{Maps fitted on facts and documents transfer differently.}
Swap columns report factual-swap success; document columns report whole-document next-token recovery. Reported pairs use the rotation-selected blocks; core pairs use half-depth blocks.
Document-fitted \tool{} and token-and-passage ridge also use passage windows. Dashes indicate unevaluated conditions.}
\label{tab:app-plato-cross-task}
\setlength{\tabcolsep}{4pt}
\begin{tabular}{@{}llrrrr@{}}
\toprule
& & \multicolumn{2}{c}{Reported seven pairs}
& \multicolumn{2}{c}{Core thirty pairs} \\
\cmidrule(lr){3-4}\cmidrule(l){5-6}
Map & Fitted on & Swaps & Documents & Swaps & Documents \\
\midrule
Rotation and one scale
& Fact keys & 0.418 & 0.268 & 0.221 & 0.041 \\
Ridge
& Fact keys & 0.370 & 0.203 & 0.313 & 0.182 \\
Rescaled ridge
& Fact keys & 0.366 & 0.236 & 0.316 & 0.251 \\
Recoloured ridge
& Fact keys & 0.357 & 0.296 & 0.307 & 0.270 \\
Whitened rotation
& Fact keys & 0.324 & 0.216 & 0.228 & 0.026 \\
Rotation and one scale
& Documents & 0.316 & 0.798 & 0.153 & 0.775 \\
Token-only ridge
& Documents & 0.078 & 0.852 & 0.114 & 0.869 \\
\tool{}, joint frame
& Documents & -- & -- & 0.276 & 0.899 \\
Token-and-passage ridge
& Documents & -- & -- & 0.235 & 0.909 \\
Self-swap reference
& -- & 0.513 & -- & 0.394 & -- \\
\bottomrule
\end{tabular}
\end{table}

\begingroup
\small
\setlength{\tabcolsep}{4pt}
\begin{longtable}{@{}lrrrrrrr@{}}
\caption{\textbf{Depth-selected results for every core pair.}
For \tool{}, the frame is refitted on token positions at each candidate depth. Both methods select their blocks using validation swaps. Block pairs are source, receiver; ``Self'' is the self-swap reference at those blocks. The final column reports exact McNemar $p$ values comparing the two methods on test swaps.
Q = Qwen3.5~9B; G = Granite~4.1~8B; O = OLMo~3~7B;
M = Ministral~3~8B; A = Apertus~8B; E = Gemma~4~12B.}
\label{tab:app-plato-pairs}\\
\toprule
& \multicolumn{3}{c}{\tool{}, token-only}
& \multicolumn{3}{c}{Fact-fitted rotation} & \\
\cmidrule(lr){2-4}\cmidrule(lr){5-7}
Pair & Blocks & Success & Self
& Blocks & Success & Self & $p$ \\
\midrule
\endfirsthead

\multicolumn{8}{l}{\tablename~\thetable\ (continued)}\\
\toprule
Pair & Blocks & Success & Self
& Blocks & Success & Self & $p$ \\
\midrule
\endhead

\midrule
\multicolumn{8}{r}{Continued on next page}\\
\endfoot

\bottomrule
\endlastfoot

Q $\to$ G & 13,16 & 0.348 & 0.536 & 14,18 & 0.248 & 0.528 & $10^{-9}$ \\
Q $\to$ O & 8,8 & 0.370 & 0.451 & 8,8 & 0.447 & 0.451 & $6\times10^{-7}$ \\
Q $\to$ M & 10,10 & 0.441 & 0.557 & 11,12 & 0.478 & 0.537 & 0.006 \\
Q $\to$ A & 11,11 & 0.304 & 0.508 & 14,14 & 0.201 & 0.393 & $10^{-16}$ \\
Q $\to$ E & 13,19 & 0.395 & 0.616 & 16,24 & 0.293 & 0.504 & $5\times10^{-12}$ \\

G $\to$ Q & 20,16 & 0.239 & 0.429 & 18,14 & 0.040 & 0.462 & $4\times10^{-55}$ \\
G $\to$ O & 20,16 & 0.286 & 0.345 & 12,10 & 0.021 & 0.454 & $3\times10^{-54}$ \\
G $\to$ M & 14,12 & 0.235 & 0.524 & 16,14 & 0.032 & 0.487 & $6\times10^{-57}$ \\
G $\to$ A & 14,11 & 0.144 & 0.511 & 4,3 & 0.104 & 0.487 & 0.0003 \\
G $\to$ E & 22,26 & 0.236 & 0.452 & 22,26 & 0.061 & 0.452 & $8\times10^{-52}$ \\

O $\to$ Q & 13,13 & 0.217 & 0.382 & 14,14 & 0.335 & 0.368 & $10^{-16}$ \\
O $\to$ G & 11,14 & 0.311 & 0.514 & 18,22 & 0.259 & 0.448 & 0.01 \\
O $\to$ M & 11,12 & 0.292 & 0.440 & 11,12 & 0.362 & 0.440 & $3\times10^{-6}$ \\
O $\to$ A & 10,10 & 0.212 & 0.484 & 10,10 & 0.428 & 0.484 & $4\times10^{-39}$ \\
O $\to$ E & 13,19 & 0.330 & 0.548 & 16,24 & 0.201 & 0.429 & $3\times10^{-15}$ \\

M $\to$ Q & 17,16 & 0.306 & 0.450 & 15,14 & 0.428 & 0.480 & $3\times10^{-22}$ \\
M $\to$ G & 14,16 & 0.296 & 0.540 & 19,22 & 0.303 & 0.465 & 0.7 \\
M $\to$ O & 12,11 & 0.284 & 0.399 & 8,8 & 0.417 & 0.461 & $5\times10^{-15}$ \\
M $\to$ A & 14,13 & 0.229 & 0.450 & 14,13 & 0.211 & 0.450 & 0.1 \\
M $\to$ E & 14,19 & 0.398 & 0.602 & 17,24 & 0.227 & 0.504 & $10^{-29}$ \\

A $\to$ Q & 14,14 & 0.252 & 0.471 & 18,18 & 0.295 & 0.319 & 0.001 \\
A $\to$ G & 14,18 & 0.262 & 0.523 & 11,14 & 0.570 & 0.522 & $3\times10^{-75}$ \\
A $\to$ O & 5,5 & 0.217 & 0.465 & 5,5 & 0.431 & 0.465 & $2\times10^{-35}$ \\
A $\to$ M & 13,14 & 0.335 & 0.488 & 13,14 & 0.167 & 0.488 & $8\times10^{-39}$ \\
A $\to$ E & 13,19 & 0.349 & 0.600 & 16,24 & 0.289 & 0.497 & $2\times10^{-5}$ \\

E $\to$ Q & 22,14 & 0.294 & 0.477 & 22,14 & 0.456 & 0.477 & $2\times10^{-36}$ \\
E $\to$ G & 22,18 & 0.253 & 0.527 & 22,18 & 0.266 & 0.527 & 0.4 \\
E $\to$ O & 22,14 & 0.299 & 0.378 & 17,11 & 0.374 & 0.421 & $8\times10^{-6}$ \\
E $\to$ M & 22,15 & 0.326 & 0.464 & 17,12 & 0.450 & 0.522 & $10^{-17}$ \\
E $\to$ A & 19,13 & 0.184 & 0.452 & 19,13 & 0.189 & 0.452 & 0.7 \\

\end{longtable}
\endgroup

\subsection{Content transfer}
\label{app:content}

\subsubsection{Unknown facts}
\label{app:facts}

We screen the first 8{,}000 true CounterFact statements \citep{meng2022locating}. A source knows a fact if its top next token is the answer's first token; the receiver does not know it if that token falls outside its top ten. We retain up to 150 facts per directed pair, giving 1{,}717 pair-specific cases.
We translate the source's states at the prompt positions and score the answer token in the receiver's next-token distribution.
All results use the joint frame.

\begin{table}[H]
\centering
\small
\caption{\textbf{Translated states transfer facts unknown to the receiver.}
Top-$k$ answer-token accuracy, averaged over 30 directed pairs.
The receiver's native top-10 accuracy is zero by selection.
``Other content'' translates states from a different prompt.}
\label{tab:app-unknown-facts}
\setlength{\tabcolsep}{6pt}
\begin{tabular}{@{}lrrrr@{}}
\toprule
States supplied & Top-1 & Top-5 & Top-10 & Top-20 \\
\midrule
Receiver's own states
& 0.00 & 0.00 & 0.00 & 0.41 \\
Receiver's mean state
& 0.00 & 0.00 & 0.00 & 0.00 \\
Other content
& $0.00\pm0.00$ & 0.01 & $0.01\pm0.01$ & 0.02 \\
Ridge
& $0.09\pm0.02$ & 0.31 & $0.41\pm0.05$ & 0.53 \\
Loss-trained stitch
& $0.20\pm0.02$ & 0.53 & $0.66\pm0.03$ & 0.75 \\
\tool{}
& $0.21\pm0.03$ & 0.53 & $0.65\pm0.04$ & 0.77 \\
\bottomrule
\end{tabular}
\end{table}

\begin{table}[H]
\centering
\small
\caption{\textbf{Control on facts both models know.}
Both models rank the answer token first before translation.
Evaluation includes 871--1{,}200 facts per directed pair.
The receiver's own states preserve the correct answer.}
\label{tab:app-known-facts}
\setlength{\tabcolsep}{6pt}
\begin{tabular}{@{}lrrr@{}}
\toprule
States supplied & Top-1 & Top-5 & Top-10 \\
\midrule
Receiver's own states
& 1.00 & 1.00 & 1.00 \\
Ridge
& $0.33\pm0.04$ & 0.63 & $0.70\pm0.06$ \\
Loss-trained stitch
& $0.63\pm0.03$ & 0.89 & $0.93\pm0.02$ \\
\tool{}
& $0.63\pm0.04$ & 0.90 & $0.93\pm0.02$ \\
\bottomrule
\end{tabular}
\end{table}

\begin{table}[H]
\centering
\small
\caption{\textbf{Unknown-fact transfer for every directed pair.}
Each cell gives top-1 / top-10 accuracy, with the number of facts beneath it. Rows are sources and columns receivers.
Q = Qwen3.5~9B; G = Granite~4.1~8B; O = OLMo~3~7B;
M = Ministral~3~8B; E = Gemma~4~12B; A = Apertus~8B.
Several pairs contain fewer than 30 facts.}
\label{tab:app-facts-pairs}
\setlength{\tabcolsep}{5pt}
\begin{tabular}{@{}lccccccc@{}}
\toprule
Source / Receiver & Q & G & O & M & E & A & Mean \\
\midrule
Q
& --
& \shortstack{0.15 / 0.60\\(20)}
& \shortstack{0.38 / 0.84\\(79)}
& \shortstack{0.49 / 0.83\\(41)}
& \shortstack{0.21 / 0.67\\(24)}
& \shortstack{0.09 / 0.52\\(23)}
& 0.26 / 0.69 \\
\addlinespace
G
& \shortstack{0.33 / 0.82\\(66)}
& --
& \shortstack{0.16 / 0.71\\(122)}
& \shortstack{0.24 / 0.82\\(76)}
& \shortstack{0.33 / 0.78\\(54)}
& \shortstack{0.00 / 0.28\\(29)}
& 0.21 / 0.68 \\
\addlinespace
O
& \shortstack{0.50 / 0.86\\(22)}
& \shortstack{0.18 / 0.73\\(11)}
& --
& \shortstack{0.44 / 0.93\\(27)}
& \shortstack{0.31 / 0.88\\(26)}
& \shortstack{0.00 / 0.40\\(10)}
& 0.29 / 0.76 \\
\addlinespace
M
& \shortstack{0.42 / 0.79\\(43)}
& \shortstack{0.12 / 0.62\\(16)}
& \shortstack{0.38 / 0.84\\(81)}
& --
& \shortstack{0.31 / 0.67\\(39)}
& \shortstack{0.04 / 0.36\\(25)}
& 0.25 / 0.66 \\
\addlinespace
E
& \shortstack{0.19 / 0.62\\(98)}
& \shortstack{0.07 / 0.49\\(55)}
& \shortstack{0.11 / 0.63\\(150)}
& \shortstack{0.07 / 0.50\\(121)}
& --
& \shortstack{0.00 / 0.07\\(72)}
& 0.09 / 0.46 \\
\addlinespace
A
& \shortstack{0.29 / 0.70\\(66)}
& \shortstack{0.14 / 0.58\\(36)}
& \shortstack{0.21 / 0.83\\(138)}
& \shortstack{0.17 / 0.71\\(86)}
& \shortstack{0.10 / 0.56\\(61)}
& --
& 0.18 / 0.67 \\
\midrule
Mean
& 0.35 / 0.76 & 0.13 / 0.61 & 0.25 / 0.77
& 0.28 / 0.76 & 0.25 / 0.71 & 0.03 / 0.33
& 0.21 / 0.65 \\
\bottomrule
\end{tabular}
\end{table}

\subsubsection{Photographs}
\label{app:images}

The multimodal sources are Qwen3.5~9B, Ministral~3~8B, and Gemma~4~12B; the text-only receivers are Granite~4.1~8B, OLMo~3~7B, and Apertus~8B. Each source reads a photograph
followed by ``This picture shows''. We translate its image and text-position states into the receiver, which generates 32 tokens. The maps are fitted on English text only.

We use the first 100 MS COCO \texttt{val2017} photographs ordered by filename, shared across all nine pairs. CLIP ViT-B/32 ranks the 100 images by similarity to each
generated description. Chance top-1 and top-10 retrieval are 0.01 and 0.10, respectively.

\begin{table}[H]
\centering
\small
\caption{\textbf{Text-only receivers describe translated image content.}
Top-$k$ image retrieval, averaged over nine source--receiver pairs.
Source descriptions are a reference generated by the multimodal source. ``No image'' supplies no translated states.
``Text positions only'' omits the image-position states.
All translation results use the joint frame.}
\label{tab:app-photos}
\setlength{\tabcolsep}{6pt}
\begin{tabular}{@{}lrrr@{}}
\toprule
Condition & Top-1 & Top-5 & Top-10 \\
\midrule
Source's own description
& $0.79\pm0.00$ & 0.99 & $1.00\pm0.00$ \\
No image
& 0.01 & 0.05 & 0.10 \\
Other photograph
& $0.00\pm0.00$ & 0.03 & $0.08\pm0.01$ \\
Text positions only
& $0.01\pm0.00$ & 0.05 & $0.10\pm0.01$ \\
Ridge
& $0.18\pm0.06$ & 0.36 & $0.45\pm0.09$ \\
Loss-trained stitch
& $0.23\pm0.06$ & 0.44 & $0.51\pm0.10$ \\
\tool{}
& $0.29\pm0.07$ & 0.52 & $0.58\pm0.10$ \\
\bottomrule
\end{tabular}
\end{table}

\begin{table}[H]
\centering
\small
\caption{\textbf{Image-content transfer for every pair.}
Entries are top-1 / top-10 retrieval on the same 100 photographs.
Rows identify multimodal sources and columns text-only receivers.}
\label{tab:app-photo-pairs}
\setlength{\tabcolsep}{5pt}
\begin{tabular}{@{}llcccc@{}}
\toprule
Method & Source & Granite 4.1 & OLMo 3 & Apertus & Mean \\
\midrule
\tool{}
& Qwen3.5 9B
& 0.47 / 0.89 & 0.42 / 0.80 & 0.07 / 0.27 & 0.32 / 0.65 \\
& Ministral 3 8B
& 0.64 / 0.95 & 0.39 / 0.74 & 0.18 / 0.49 & 0.40 / 0.73 \\
& Gemma 4 12B
& 0.35 / 0.73 & 0.05 / 0.24 & 0.02 / 0.11 & 0.14 / 0.36 \\
& Mean
& 0.49 / 0.86 & 0.29 / 0.59 & 0.09 / 0.29 & 0.29 / 0.58 \\
\midrule
Ridge
& Qwen3.5 9B
& 0.51 / 0.86 & 0.25 / 0.76 & 0.06 / 0.23 & 0.27 / 0.62 \\
& Ministral 3 8B
& 0.34 / 0.68 & 0.10 / 0.38 & 0.01 / 0.21 & 0.15 / 0.42 \\
& Gemma 4 12B
& 0.22 / 0.57 & 0.06 / 0.26 & 0.03 / 0.12 & 0.10 / 0.32 \\
& Mean
& 0.36 / 0.70 & 0.14 / 0.47 & 0.03 / 0.19 & 0.18 / 0.45 \\
\midrule
Loss-trained stitch
& Qwen3.5 9B
& 0.29 / 0.58 & 0.35 / 0.79 & 0.02 / 0.19 & 0.22 / 0.52 \\
& Ministral 3 8B
& 0.47 / 0.85 & 0.41 / 0.84 & 0.00 / 0.12 & 0.29 / 0.60 \\
& Gemma 4 12B
& 0.30 / 0.66 & 0.22 / 0.45 & 0.01 / 0.10 & 0.18 / 0.40 \\
& Mean
& 0.35 / 0.70 & 0.33 / 0.69 & 0.01 / 0.14 & 0.23 / 0.51 \\
\bottomrule
\end{tabular}
\end{table}

The paired top-1 improvement is 0.06 over the loss-trained stitch (95\% interval: $-0.01$ to 0.12) and 0.11 over ridge (0.04 to 0.19).

\subsubsection{Linear probes}
\label{app:probes}

We train logistic probes on sentence-averaged states from one model in the joint frame and apply them unchanged to another. We center each receiver's coordinates using its unlabeled
task sentences, where no receiver labels are used for transfer.

\begin{table}[H]
\centering
\small
\caption{\textbf{Linear probes transfer through the shared frame.}
Accuracy on four classification tasks. 
Receiver-specific results average six models; transfer results average 30 directed pairs. 
Ridge maps receiver states into the source model's coordinates before applying its native probe. 
Receiver-specific accuracy is unchanged between raw and frame coordinates.}
\label{tab:app-probes}
\setlength{\tabcolsep}{6pt}
\begin{tabular}{@{}lrrrrr@{}}
\toprule
Probe & SST-2 & AG News & Emotion & Yelp & Mean \\
\midrule
Receiver's own
& 0.93 & 0.92 & 0.70 & 0.95 & 0.87 \\
Transferred through \tool{}
& 0.91 & 0.89 & 0.64 & 0.95 & 0.85 \\
Transferred through ridge
& 0.87 & 0.81 & 0.57 & 0.93 & 0.80 \\
Transferred through random rotation
& 0.51 & 0.22 & 0.27 & 0.46 & 0.37 \\
Majority class
& 0.51 & 0.26 & 0.35 & 0.53 & 0.41 \\
\bottomrule
\end{tabular}
\end{table}

\subsection{Dictionary}
\label{app:dictionary}

\subsubsection{Training and counting features}
\label{app:dicttrain}

We train one TopK SAE on the six models' passage states pooled in the frozen 4{,}096-dimensional frame, with 16 active features per state. Training uses 233{,}786 windows from 13{,}775 documents; evaluation uses 12{,}197 windows from 725 held-out documents.
The SAE receives no model identifier and has no term rewarding cross-model agreement.

A feature is counted if it activates on at least 20 held-out windows, averaged over models. A counted feature is \emph{shared} if its activations correlate at $r \geq 0.7$ across every one of the 15 model pairs. Its weakest correlation is the minimum of those 15 correlations. FVE denotes the fraction of held-out passage-state variance reconstructed by the dictionary, averaged over models.

\subsubsection{Larger dictionaries}
\label{app:dictsizes}

\begin{table}[H]
\centering
\small
\caption{\textbf{The number of shared features peaks near 1{,}300.}
Each row is a separately trained dictionary in the joint frame.
Sharing is measured among counted features on held-out documents.
Weakest correlation is summarized by its median over counted features. Mismatching passage windows yields zero shared features at every size. Three-seed results appear in \S\ref{app:seeds}.}
\label{tab:app-dict-sizes}
\setlength{\tabcolsep}{6pt}
\begin{tabular}{@{}rrrrrr@{}}
\toprule
Features & Counted & Shared & Shared (\%)
& \shortstack{Weakest correlation\\(median)} & FVE \\
\midrule
128    & 128   & 127   & 99.2 & 0.91 & 0.33 \\
256    & 256   & 247   & 96.5 & 0.89 & 0.37 \\
512    & 507   & 478   & 94.3 & 0.86 & 0.40 \\
1{,}024 & 1{,}000 & 850   & 85.0 & 0.81 & 0.43 \\
2{,}048 & 1{,}800 & 1{,}183 & 65.7 & 0.75 & 0.45 \\
4{,}096 & 2{,}281 & 1{,}325 & 58.1 & 0.73 & 0.45 \\
8{,}192 & 2{,}303 & 1{,}227 & 53.3 & 0.71 & 0.45 \\
\bottomrule
\end{tabular}
\end{table}

\begin{table}[H]
\centering
\small
\caption{\textbf{Shared features also emerge after alignment
without paired text.}
The frame is fitted without paired contextual states.
Dictionaries are trained on pooled passage states, and corresponding held-out windows are used to measure feature agreement. Counting and sharing criteria match \autoref{tab:app-dict-sizes}.}
\label{tab:app-dict-unpaired}
\setlength{\tabcolsep}{6pt}
\begin{tabular}{@{}rrrrr@{}}
\toprule
Features & Counted & Shared & Shared (\%) & FVE \\
\midrule
128    & 128   & 119 & 93.0 & 0.30 \\
256    & 256   & 225 & 87.9 & 0.33 \\
512    & 508   & 407 & 80.1 & 0.36 \\
1{,}024 & 988   & 575 & 58.2 & 0.39 \\
2{,}048 & 1{,}761 & 648 & 36.8 & 0.41 \\
4{,}096 & 2{,}429 & 640 & 26.3 & 0.42 \\
\bottomrule
\end{tabular}
\end{table}

\begin{table}[H]
\centering
\small
\caption{\textbf{Larger dictionaries benefit from more fitting text.}
Dictionaries are retrained on subsets of the passage-training documents and evaluated on the same held-out windows. The 512-feature dictionary approaches its full-data sharing rate with approximately half the documents, while sharing in the 2{,}048-feature dictionary continues to increase.}
\label{tab:app-dict-data}
\setlength{\tabcolsep}{6pt}
\begin{tabular}{@{}rrrrrr@{}}
\toprule
& & \multicolumn{2}{c}{512 features}
& \multicolumn{2}{c}{2{,}048 features} \\
\cmidrule(lr){3-4}\cmidrule(l){5-6}
Documents & Windows & Shared (\%) & FVE & Shared (\%) & FVE \\
\midrule
1{,}450  & 24{,}534  & 75.1 & 0.34 & 44.7 & 0.34 \\
2{,}900  & 49{,}416  & 87.6 & 0.37 & 49.8 & 0.39 \\
6{,}525  & 110{,}895 & 94.1 & 0.40 & 59.1 & 0.42 \\
13{,}775 & 233{,}786 & 94.3 & 0.40 & 65.7 & 0.45 \\
\bottomrule
\end{tabular}
\end{table}

\subsubsection{Controls and further baselines}
\label{app:dictcontrols}

We train all dictionary baselines on the same passage windows with the same sparsity (our TopK SAE retains only 16 active features per passage state). Matched dictionaries fit one SAE per model and identify corresponding features by activation correlation.
The crosscoder uses shared features with separate encoders and decoders for each model.

\begin{table}[H]
\centering
\small
\caption{\textbf{The aligned dictionary shares more features at comparable reconstruction accuracy.}
Single-seed results; three-seed comparisons appear in \S\ref{app:seeds}. Sharing is measured among counted features.
For matched dictionaries, a feature must have a corresponding feature at $r \geq 0.7$ in every other model.
Cross FVE reconstructs a receiver's states using features computed from a source's states. FVE, cross FVE, and dictionary parameter counts are reported at 512 features.
Parameter counts exclude alignment maps; cross FVE is undefined for the matched-dictionary baseline.}
\label{tab:app-dict-baselines}
\setlength{\tabcolsep}{4pt}
\begin{tabular}{@{}lrrrrrrr@{}}
\toprule
& \multicolumn{4}{c}{Shared features (\%)}
& & & \\
\cmidrule(lr){2-5}
Method & 128 & 256 & 512 & 1{,}024
& FVE & Cross FVE & Parameters \\
\midrule
Matched dictionaries
& 20.7 & 18.6 & 12.3 & 10.0 & 0.41 & -- & 25.2M \\
Crosscoder
& 24.2 & 15.6 & 14.6 & 13.7 & 0.40 & 0.23 & 25.2M \\
\tool{}, unpaired frame
& 93.0 & 87.9 & 80.1 & 58.2 & 0.36 & 0.28 & 4.2M \\
\tool{}, joint frame
& 99.2 & 96.5 & 94.3 & 85.0 & 0.40 & 0.35 & 4.2M \\
\bottomrule
\end{tabular}
\end{table}

\begin{table}[H]
\centering
\small
\caption{\textbf{Shared features require learned representations and alignment.}
Controls use 512-feature dictionaries. Rows 3--5 use a simplified passage-only alignment with one scale per model, treating trained and randomly initialized models identically. Row 3 is therefore the reference for those random-model controls.
Without alignment, sharing is also zero at dictionary sizes 128, 256, and 1{,}024.}
\label{tab:app-dict-controls}
\setlength{\tabcolsep}{5pt}
\begin{tabular}{@{}lp{0.43\linewidth}rrrr@{}}
\toprule
& Condition & Counted & Shared & Shared (\%) & FVE \\
\midrule
1 & \tool{}, joint frame
& 507 & 478 & 94.3 & 0.40 \\

2 & No alignment: one pooled SAE on native model coordinates
& 512 & 0 & 0.0 & 0.31 \\

3 & Simplified frame, trained models
& 500 & 446 & 89.2 & 0.53 \\

4 & Simplified frame, randomly initialized models
& 512 & 0 & 0.0 & 0.14 \\

5a & Randomly initialized models, matched dictionaries
& 3{,}072 & 0 & 0.0 & 0.14 \\

5b & Randomly initialized models, crosscoder
& 512 & 0 & 0.0 & 0.11 \\

6 & Mismatched passage windows when scoring the joint-frame SAE
& 507 & 0 & 0.0 & -- \\
\bottomrule
\end{tabular}
\end{table}

A separate control replaces the rotations with general linear maps into one reference model's coordinates. At 512 features, it yields 99.4\% sharing, with FVE 0.51 in the reference

\subsubsection{Where a passage state's variance goes}
\label{app:variance}

The sparse dictionary reconstructs only part of the variance shared across models. We estimate the common component by averaging the six models' aligned passage states, then separate shared variance explained by the dictionary from shared variance left unexplained. Variance outside this estimated ''common'' component is labeled as model-specific for this analysis.

\begin{table}[H]
\centering
\small
\caption{\textbf{Shared variance remains outside the sparse dictionary.}
Entries are fractions of total held-out passage-state variance.
The last three columns partition that variance, up to rounding.
$K$ is the number of active features per state.
The decomposition was not computed for the main 512-feature, $K=16$ dictionary, whose FVE is 0.40.}
\label{tab:app-variance}
\setlength{\tabcolsep}{6pt}
\begin{tabular}{@{}rrrrrr@{}}
\toprule
Features & $K$ & FVE
& \shortstack{Shared and\\explained}
& \shortstack{Shared, not\\explained}
& Model-specific \\
\midrule
256     & 16 & 0.37 & 0.34 & 0.36 & 0.30 \\
256     & 32 & 0.41 & 0.38 & 0.33 & 0.30 \\
256     & 64 & 0.45 & 0.42 & 0.29 & 0.29 \\
1{,}024 & 64 & 0.54 & 0.49 & 0.20 & 0.31 \\
\bottomrule
\end{tabular}
\end{table}

Increasing $K$ captures more shared variance while leaving the estimated model-specific fraction approximately unchanged. At 1{,}024 features and $K=64$, 964 features meet the sharing criterion. This improvement reduces sparsity: in the 256-feature dictionary, the median feature activates on 22\% of windows at $K=64$, compared with 6\% at $K=16$.

For comparison, the leading 256 principal components of pooled states explain 0.52 of the variance, compared with 0.37 for the 256-feature dictionary at $K=16$. The dictionary trades reconstruction accuracy for a sparse representation.

\subsubsection{Seeds}
\label{app:seeds}

We train three seeds of each method at four dictionary sizes.
A feature recurs if another seed contains a feature whose activations correlate with it at $r \geq 0.7$ on held-out windows.
Recurrence is measured from seed 0 and averaged over comparisons with the other two seeds.

\begin{table}[H]
\centering
\small
\caption{\textbf{Cross-model sharing persists across dictionary fits.}
Percentage of counted features meeting the sharing criterion, reported as mean $\pm$ standard deviation over three seeds.
FVE varies by less than 0.001 across seeds for every method.}
\label{tab:app-seed-sharing}
\setlength{\tabcolsep}{6pt}
\begin{tabular}{@{}lrrrr@{}}
\toprule
Method & 128 & 256 & 512 & 1{,}024 \\
\midrule
Matched dictionaries
& $23.0\pm2.1$ & $18.8\pm0.3$
& $12.6\pm0.3$ & $10.5\pm0.7$ \\
Crosscoder
& $26.3\pm2.0$ & $14.6\pm1.5$
& $13.2\pm1.4$ & $13.2\pm0.5$ \\
\tool{}, unpaired frame
& $93.2\pm1.2$ & $88.3\pm0.7$
& $79.5\pm0.5$ & $58.2\pm0.7$ \\
\tool{}, joint frame
& $99.0\pm0.5$ & $97.1\pm0.9$
& $94.1\pm0.6$ & $85.7\pm1.0$ \\
\bottomrule
\end{tabular}
\end{table}

\begin{table}[H]
\centering
\small
\caption{\textbf{Individual features recur more often after alignment.}
Percentage of seed-0 features with a corresponding feature in another seed, averaged over the two comparisons.}
\label{tab:app-seed-recurrence}
\setlength{\tabcolsep}{6pt}
\begin{tabular}{@{}lrrrr@{}}
\toprule
Method & 128 & 256 & 512 & 1{,}024 \\
\midrule
Matched dictionaries & 64 & 61 & 52 & 42 \\
Crosscoder & 74 & 66 & 59 & 52 \\
\tool{}, unpaired frame & 86 & 83 & 76 & 73 \\
\tool{}, joint frame & 84 & 81 & 77 & 65 \\
\bottomrule
\end{tabular}
\end{table}

\begin{table}[H]
\centering
\small
\caption{\textbf{Features shared across models are more likely to recur across seeds.}
Recurrence in the joint frame, separated by whether the seed-0 feature meets the cross-model sharing criterion.}
\label{tab:app-seed-shared-split}
\setlength{\tabcolsep}{6pt}
\begin{tabular}{@{}rrrr@{}}
\toprule
Dictionary size
& \shortstack{Shared features\\that recur (\%)}
& \shortstack{Unshared features\\that recur (\%)}
& \shortstack{Unshared\\features ($n$)} \\
\midrule
256     & 82 & 50 & 10 \\
512     & 78 & 57 & 29 \\
1{,}024 & 70 & 40 & 153 \\
\bottomrule
\end{tabular}
\end{table}

\subsubsection{Held-out model}
\label{app:heldout}

For each core model, we fit the frame and 512-feature dictionary on the other five, freeze both, and attach the held-out model by fitting only its map. Agreement requires activation correlation at $r \geq 0.7$ with every training model.

\begin{table}[H]
\centering
\small
\caption{\textbf{A frozen dictionary generalizes through a new model's alignment map.}
Agreement is the percentage of counted features meeting the criterion in the held-out model. The FVE ratio compares reconstruction in that model's own coordinates with a dictionary trained on that model alone.
``Rotation'' fits only the held-out model's alignment;
``trained'' learns a model-specific encoder and decoder;
``linear'' fits a general linear map into the frame.}
\label{tab:attach}
\setlength{\tabcolsep}{5pt}
\begin{tabular}{@{}lrrrrrr@{}}
\toprule
& \multicolumn{3}{c}{Agreement (\%)}
& \multicolumn{3}{c}{FVE ratio} \\
\cmidrule(lr){2-4}\cmidrule(l){5-7}
Held-out model
& Rotation & Trained & Linear
& Rotation & Trained & Linear \\
\midrule
Qwen3.5 9B
& 96.1 & 97.6 & 97.4 & 0.959 & 0.971 & 0.810 \\
Granite 4.1 8B
& 93.7 & 97.2 & 97.2 & 0.936 & 0.955 & 0.774 \\
OLMo 3 7B
& 95.5 & 96.8 & 96.6 & 0.943 & 0.960 & 0.809 \\
Ministral 3 8B
& 95.9 & 96.6 & 96.8 & 0.962 & 0.971 & 0.863 \\
Gemma 4 12B
& 95.7 & 97.4 & 97.6 & 0.957 & 0.974 & 0.813 \\
Apertus 8B
& 92.0 & 96.1 & 96.9 & 0.922 & 0.947 & 0.833 \\
\midrule
Mean
& 94.8 & 97.0 & 97.1 & 0.947 & 0.963 & 0.817 \\
\bottomrule
\end{tabular}
\end{table}

We also apply the frozen six-model dictionary to fourteen additional models, each attached by one map. Here we use a stricter agreement term, requiring correlation with all six core models.

\begin{table}[H]
\centering
\small
\caption{\textbf{The same dictionary transfers across model sizes and residual-stream widths.}
Agreement counts features among the 507 active features of the frozen 512-feature dictionary. Weakest correlation is the median over features of their lowest correlation with a core model.
FVE is held-out passage-state variance explained (core-model reference: 0.40). Mismatched windows yield zero agreeing features in every model.}
\label{tab:app-dict-attached}
\setlength{\tabcolsep}{4pt}
\begin{tabular}{@{}lrrrrrr@{}}
\toprule
Model & Parameters & Width
& \shortstack{Agree\\(of 507)}
& \shortstack{Agree\\(\%)}
& \shortstack{Weakest\\correlation}
& FVE \\
\midrule
SmolLM2 135M
& 135M & 576 & 190 & 37.5 & 0.67 & 0.39 \\
Llama 3.2 1B
& 1B & 2{,}048 & 439 & 86.6 & 0.81 & 0.39 \\
SmolLM3 3B
& 3B & 2{,}048 & 460 & 90.7 & 0.83 & 0.34 \\
Llama 3.1 8B
& 8B & 4{,}096 & 464 & 91.5 & 0.84 & 0.31 \\
Llama 3.1 8B Instruct
& 8B & 4{,}096 & 461 & 90.9 & 0.84 & 0.31 \\
Ministral 3 8B Reasoning
& 8B & 4{,}096 & 480 & 94.7 & 0.86 & 0.36 \\
OLMo 3 7B Think
& 7B & 4{,}096 & 469 & 92.5 & 0.84 & 0.29 \\
Falcon3 10B
& 10B & 3{,}072 & 460 & 90.7 & 0.83 & 0.29 \\
Phi-4
& 14B & 5{,}120 & 473 & 93.3 & 0.85 & 0.33 \\
Ministral 3 14B
& 14B & 5{,}120 & 475 & 93.7 & 0.85 & 0.33 \\
Mistral Small 24B
& 24B & 5{,}120 & 461 & 90.9 & 0.83 & 0.29 \\
OLMo 3 32B
& 32B & 5{,}120 & 401 & 79.1 & 0.78 & 0.21 \\
Llama 3.1 70B
& 70B & 8{,}192 & 431 & 85.0 & 0.80 & 0.28 \\
Qwen2.5 72B
& 72B & 8{,}192 & 363 & 71.6 & 0.75 & 0.18 \\
\midrule
Mean, all fourteen
& & & & 84.9 & & 0.31 \\
Mean, thirteen excluding SmolLM2
& & & & 88.6 & & 0.30 \\
\bottomrule
\end{tabular}
\end{table}

\subsubsection{Token-level dictionary}
\label{app:tokendict}

We repeat dictionary training on individual token states using the same approach and 16 active features per state. Counting and sharing are evaluated on held-out token positions rather than passage windows.

\begin{table}[H]
\centering
\small
\caption{\textbf{The shared frame also supports token-level features.}
Single-seed results. Sharing is measured among counted features.
FVE and cross FVE are reported at 512 features, as defined in \S\ref{app:dictcontrols}. Cross FVE is undefined for matched dictionaries. For \tool{}, shared/counted features are 225/256, 414/510, 674/1{,}018, and 995/3{,}136 at the four sizes.}
\label{tab:app-token-dict}
\setlength{\tabcolsep}{5pt}
\begin{tabular}{@{}lrrrrrr@{}}
\toprule
& \multicolumn{4}{c}{Shared features (\%)} & & \\
\cmidrule(lr){2-5}
Method & 256 & 512 & 1{,}024 & 4{,}096 & FVE & Cross FVE \\
\midrule
Matched dictionaries
& 11.3 & 8.2 & 6.4 & 4.5 & 0.29 & -- \\
Crosscoder
& 25.7 & 21.3 & 17.3 & 12.3 & 0.26 & 0.14 \\
\tool{}
& 87.9 & 81.2 & 66.2 & 31.7 & 0.27 & 0.20 \\
\bottomrule
\end{tabular}
\end{table}

At 512 features, the shared-frame dictionary has lower agreement on token states than passage states (81.2\% versus 94.3\%) and reconstructs less variance (0.27 versus 0.40).

\subsubsection{Feature labels and a second tree}
\label{app:trees}

\paragraph{Feature labels.}
For each shared feature, gpt-4o-mini receives its ten most activating training passages, each from a different document, and writes a label of at most twelve words. Passage activations are averaged over the six models. Labels name features in figures and specify concepts for steering; they do not enter alignment fitting or feature-sharing measurements.

To evaluate a label, the judge receives ten held-out passages in random order, five where the feature activates in at least three models and five where it activates in none. Given only the label and passage, it predicts whether they match. We report balanced accuracy and repeat the evaluation with another feature's label as a control.

\begin{table}[H]
\centering
\small
\caption{\textbf{Feature labels identify activating passages
above the mismatched-label control.}
Scores are balanced accuracy, with chance 0.50.
The control substitutes another feature's label.}
\label{tab:app-labels}
\setlength{\tabcolsep}{6pt}
\begin{tabular}{@{}rrrrrr@{}}
\toprule
Dictionary size & Features scored & Mean & Median
& \shortstack{Scoring $\geq 0.8$\\(\%)}
& Control \\
\midrule
256 & 200 & 0.65 & 0.60 & 23 & 0.49 \\
512 & 477 & 0.68 & 0.70 & 32 & 0.49 \\
\bottomrule
\end{tabular}
\end{table}

\paragraph{Feature trees.}
We train separate dictionaries at each size and link each feature to the feature in the next smaller dictionary with which its activations correlate most on held-out windows.
Of the 128 roots, 61 have at least two children at size 256 and four grandchildren at size 512.

The second tree below concerns site boilerplate rather than the enriched ghosts-and-hauntings topic. Its root activates on 8.2\% of windows; 5\% of those windows come from themed documents. All eighteen nodes are shared across the six models.
Mean parent--child correlation is 0.65, with a minimum of 0.33.

\begin{table}[H]
\centering
\small
\caption{\textbf{A second feature tree outside the illustrative ghosts-and-hauntings topic.}
The root is feature 6 of the 128-feature dictionary.
Parentheses report correlation with the parent feature.
Descriptions are written from each node's top passages;
they are illustrative descriptions rather than the
machine-generated labels evaluated above.}
\label{tab:app-second-tree}
\setlength{\tabcolsep}{5pt}
\begin{tabular}{@{}p{0.20\linewidth}p{0.28\linewidth}p{0.46\linewidth}@{}}
\toprule
128 features & 256 features & 512 features \\
\midrule
Site boilerplate and notices
& Encyclopedia and copyright credits (0.83)
& Essay-service promotions (0.77);
``see more articles'' footers (0.66);
quoted founding documents (0.51). \\[4pt]

& Dictionary and word-list navigation (0.68)
& Name and word popularity pages (0.79). \\[4pt]

& Subscription and paywall prompts (0.65)
& Log-in prompts (0.70);
subscriber-only notices (0.70);
newsletter and support requests (0.64);
contact lines (0.36). \\[4pt]

& Source and republication credits (0.60)
& Copyright and return-to-main-page footers (0.81);
broadcast segment credits (0.33). \\[4pt]

& Legal disclaimers (0.60)
& Opinion-of-the-author disclaimers (0.86);
license statements (0.59). \\
\bottomrule
\end{tabular}
\end{table}

\subsection{Steering}
\label{app:steering}

\subsubsection{Protocol}
\label{app:steerprotocol}

\begin{table}[H]
\centering
\small
\caption{\textbf{Steering evaluation protocol.}
We evaluate concept expression and fluency separately, then combine them through their harmonic mean. Scores range from 0 to 2 (a score of 1 is not a mathematical ceiling.)}
\label{tab:app-steering-protocol}
\setlength{\tabcolsep}{5pt}
\begin{tabular}{@{}p{0.18\linewidth}p{0.77\linewidth}@{}}
\toprule
Component & Procedure \\
\midrule
Concepts
& Sample 50 features uniformly at random from the 478 shared features of the 512-feature dictionary. Use their generated labels as target concepts (\S\ref{app:trees}). \\[4pt]

Openers
& Twenty handwritten neutral sentence openers: ten for strength selection and ten for evaluation. Examples include ``The town council met on Tuesday evening to discuss''
and ``In this article we explain how to''. \\[4pt]

Intervention
& Add strength times direction to the residual stream at the frame's read/write block, at every position. \\[4pt]

Generation
& Generate 128 new tokens with temperature 0.8 and nucleus sampling at $p=0.9$. \\[4pt]

Strengths
& Evaluate 2, 4, 6, 8, 12, 16, 24, and 32.
For each feature and model, match all directions to the norm of the translated SAE feature at its 95th-percentile activation. \\[4pt]

Judge
& gpt-4o-mini uses AxBench's concept and fluency prompts \citep{wu2025axbenchsteeringllmssimple}, scoring each from 0 to 2. For concept expression, it sees the label and continuation, excluding the opener. For fluency, it sees the opener and continuation together. \\[4pt]

Combined score
& Harmonic mean of concept and fluency, set to zero if either rating is zero. We omit instruction following because the evaluation uses neutral text continuations. \\[4pt]

Selection
& For each model, method, and feature, choose the strength maximizing mean score on the ten selection openers, breaking ties toward lower strength. Report performance on the ten held-out openers at that strength. \\[4pt]

Ratings
& The main run contains 155{,}000 ratings, including 130 unreadable responses scored zero. Written-example runs add 11{,}000 and 282{,}000 ratings. \\
\bottomrule
\end{tabular}
\end{table}

\subsubsection{How each direction is computed}
\label{app:directions}

\begin{table}[H]
\centering
\small
\caption{\textbf{Construction of steering directions and controls.}
All directions are norm-matched before strength selection.
Directions are transferred using the linear parts of the
read/write maps; mean offsets apply to states, not directions.
Transferred directions are evaluated across all 30 directed
core-model pairs.}
\label{tab:app-directions}
\setlength{\tabcolsep}{5pt}
\begin{tabular}{@{}p{0.30\linewidth}p{0.65\linewidth}@{}}
\toprule
Direction or control & Construction \\
\midrule
Concept named in the prompt
& Prepend ``This text is about \{label\}.'' to the opener,
without a residual intervention. \\[4pt]

Shared SAE feature
& Write the shared dictionary's decoder direction for the
feature into the receiver through its alignment map. \\[4pt]

Shared SAE feature, model held out
& Fit the frame and dictionary on five models, attach the sixth,
and write the frozen decoder direction through its map.
Sample 50 shared features from that five-model dictionary. \\[4pt]

Own difference of means
& In the receiver's states, subtract the mean of all training
passages from the mean of passages activating the feature. \\[4pt]

Difference of means, transferred through \tool{}
& Compute another model's difference-of-means direction,
read it into the frame, and write it into the receiver. \\[4pt]

Difference of means, transferred through ridge
& Transfer the same source direction using a pairwise ridge
map fitted on paired training passages. \\[4pt]

Crosscoder feature
& Select the crosscoder feature most correlated with the
shared feature and use its receiver-specific decoder direction. \\[4pt]

Own-dictionary feature
& Select the best-matching feature from a 512-feature dictionary
trained on the receiver alone and use its decoder direction. \\[4pt]

Difference of means pooled across models
& Normalize each of the six models' difference-of-means
directions to unit length in the frame, average them,
and write the result into the receiver. \\[4pt]

Written-example direction, own
& A judge writes 30 short passages per concept.
In the receiver, subtract the mean state of passages for
the other 49 concepts from the mean for the target concept.
This construction does not use the dictionary. \\[4pt]

Written-example direction, transferred
& Compute the written-example direction in another model
and transfer it through the shared frame. \\[4pt]

Random direction
& Sample a random direction in the frame and write it into
the receiver. \\[4pt]

No steering
& Continue the neutral opener without intervention. \\
\bottomrule
\end{tabular}
\end{table}

\subsubsection{Full results}
\label{app:steerresults}

Shared SAE directions outperform receiver-specific difference-of-means directions in all six core models.
Written-example directions score higher overall and transfer with a mean score reduction of 0.022.

\begin{table}[H]
\centering
\small
\caption{\textbf{Steering performance across all six core models.}
Mean per-continuation harmonic score on held-out openers, averaged over 50 features. DoM denotes difference of means. Transferred results average separate interventions from the other five source models, rather than pooling their directions. Held-out rows use features from the corresponding five-model dictionary.}
\label{tab:app-steering}
\setlength{\tabcolsep}{3pt}
\begin{tabular}{@{}p{0.39\linewidth}rrrrrrr@{}}
\toprule
Direction & Qwen & Granite & OLMo & Ministral & Gemma & Apertus & Mean \\
\midrule
Written examples, own
& 0.943 & 0.876 & 0.591 & 0.881 & 0.973 & 0.692 & 0.826 \\
Written examples, transferred
& 0.915 & 0.827 & 0.574 & 0.852 & 0.960 & 0.699 & 0.804 \\
Concept named in prompt
& 0.764 & 0.696 & 0.791 & 0.822 & 0.819 & 0.713 & 0.768 \\
Shared SAE feature
& 0.665 & 0.644 & 0.367 & 0.559 & 0.690 & 0.551 & 0.579 \\
Shared SAE feature, model held out
& 0.639 & 0.467 & 0.296 & 0.561 & 0.615 & 0.515 & 0.515 \\
DoM, transferred through \tool{}
& 0.599 & 0.482 & 0.331 & 0.521 & 0.632 & 0.440 & 0.501 \\
Own-dictionary feature
& 0.609 & 0.541 & 0.279 & 0.547 & 0.477 & 0.536 & 0.498 \\
DoM pooled across six models
& 0.589 & 0.497 & 0.355 & 0.506 & 0.628 & 0.408 & 0.497 \\
DoM, transferred through ridge
& 0.599 & 0.465 & 0.338 & 0.504 & 0.611 & 0.456 & 0.495 \\
Own DoM
& 0.593 & 0.427 & 0.342 & 0.506 & 0.599 & 0.432 & 0.483 \\
Own DoM, model held out
& 0.518 & 0.415 & 0.325 & 0.481 & 0.584 & 0.432 & 0.459 \\
Crosscoder feature
& 0.537 & 0.471 & 0.300 & 0.471 & 0.511 & 0.431 & 0.453 \\
Random direction
& 0.049 & 0.088 & 0.062 & 0.078 & 0.076 & 0.071 & 0.071 \\
No steering
& 0.046 & 0.107 & 0.080 & 0.081 & 0.068 & 0.066 & 0.075 \\
\bottomrule
\end{tabular}
\end{table}

\begin{table}[H]
\centering
\small
\caption{\textbf{Concept expression and fluency separately.}
Ratings range from 0 to 2. The combined score averages per-continuation harmonic means, it is not the harmonic mean of the two column averages.}
\label{tab:app-steering-components}
\setlength{\tabcolsep}{6pt}
\begin{tabular}{@{}lrrr@{}}
\toprule
Direction & Concept & Fluency & Combined score \\
\midrule
Written examples, own & 1.01 & 0.93 & 0.826 \\
Written examples, transferred & 0.97 & 0.93 & 0.804 \\
Concept named in prompt & 0.95 & 1.07 & 0.768 \\
Shared SAE feature & 0.69 & 0.92 & 0.579 \\
Shared SAE feature, model held out & 0.62 & 0.89 & 0.515 \\
DoM, transferred through \tool{} & 0.58 & 0.91 & 0.501 \\
Own-dictionary feature & 0.59 & 0.91 & 0.498 \\
DoM pooled across six models & 0.58 & 0.89 & 0.497 \\
DoM, transferred through ridge & 0.57 & 0.91 & 0.495 \\
Own DoM & 0.57 & 0.89 & 0.483 \\
Own DoM, model held out & 0.55 & 0.89 & 0.459 \\
Crosscoder feature & 0.53 & 0.92 & 0.453 \\
Random direction & 0.07 & 1.03 & 0.071 \\
No steering & 0.08 & 1.01 & 0.075 \\
\bottomrule
\end{tabular}
\end{table}

\begin{table}[H]
\centering
\small
\caption{\textbf{Paired steering-score differences.}
Intervals are 95\% bootstrap intervals over 300 feature--model combinations. These combinations share features and models, so the intervals do not account for all dependencies.
Comparisons use controls from their corresponding runs, the rerun prompt-control means range from 0.768 to 0.774.}
\label{tab:app-steering-paired}
\setlength{\tabcolsep}{5pt}
\begin{tabular}{@{}p{0.60\linewidth}rr@{}}
\toprule
Comparison & Difference & 95\% interval \\
\midrule
Shared feature minus own DoM
& $+0.096$ & $[0.062,\,0.128]$ \\
Shared feature minus crosscoder
& $+0.126$ & $[0.093,\,0.160]$ \\
Shared feature minus random direction
& $+0.508$ & $[0.465,\,0.551]$ \\
Held-out shared feature minus held-out own DoM
& $+0.056$ & $[0.023,\,0.090]$ \\
Transferred DoM through \tool{} minus own DoM
& $+0.018$ & $[-0.000,\,0.035]$ \\
Transferred DoM through ridge minus own DoM
& $+0.012$ & $[-0.006,\,0.030]$ \\
Transferred DoM: \tool{} minus ridge
& $+0.005$ & $[-0.006,\,0.016]$ \\
Written examples, own minus concept prompt
& $+0.054$ & $[0.019,\,0.089]$ \\
Written examples, own minus shared feature
& $+0.247$ & $[0.207,\,0.286]$ \\
Written examples, transferred minus own
& $-0.022$ & $[-0.041,\,-0.002]$ \\
\bottomrule
\end{tabular}
\end{table}

\begin{table}[H]
\centering
\small
\caption{\textbf{Stronger interventions eventually degrade fluency.}
Entries are concept / fluency / combined score, averaged over six models and 50 features. This diagnostic includes selection and test openers together; headline results use test openers only and select strength separately for each model and feature.}
\label{tab:app-steering-strength}
\setlength{\tabcolsep}{5pt}
\begin{tabular}{@{}rcccc@{}}
\toprule
Strength & Shared feature & Own DoM
& Written examples, own & Random \\
\midrule
2  & 0.19 / 1.07 / 0.19 & 0.19 / 1.07 / 0.18
   & 0.26 / 1.07 / 0.24 & 0.06 / 1.10 / 0.06 \\
4  & 0.49 / 1.00 / 0.44 & 0.41 / 0.99 / 0.37
   & 0.68 / 1.04 / 0.60 & 0.07 / 1.05 / 0.07 \\
6  & 0.64 / 0.86 / 0.52 & 0.54 / 0.87 / 0.46
   & 0.92 / 0.93 / 0.75 & 0.06 / 1.00 / 0.06 \\
8  & 0.66 / 0.70 / 0.47 & 0.55 / 0.73 / 0.43
   & 0.98 / 0.83 / 0.74 & 0.06 / 0.90 / 0.06 \\
12 & 0.56 / 0.43 / 0.29 & 0.49 / 0.49 / 0.30
   & 0.85 / 0.56 / 0.51 & 0.04 / 0.60 / 0.03 \\
16 & 0.44 / 0.20 / 0.12 & 0.38 / 0.27 / 0.14
   & 0.69 / 0.31 / 0.27 & 0.02 / 0.29 / 0.02 \\
24 & 0.29 / 0.05 / 0.01 & 0.23 / 0.08 / 0.02
   & 0.47 / 0.09 / 0.07 & 0.01 / 0.06 / 0.00 \\
32 & 0.26 / 0.04 / 0.01 & 0.18 / 0.06 / 0.00
   & 0.40 / 0.03 / 0.01 & 0.00 / 0.02 / 0.00 \\
\bottomrule
\end{tabular}
\end{table}

\begin{table}[H]
\centering
\small
\caption{\textbf{Strengths selected on the selection openers.}
Counts over 300 model--feature combinations.
The selected strength is evaluated on separate test openers.}
\label{tab:app-steering-selected-strengths}
\setlength{\tabcolsep}{5pt}
\begin{tabular}{@{}lrrrrrrrrr@{}}
\toprule
Direction & 2 & 4 & 6 & 8 & 12 & 16 & 24 & 32 & Median \\
\midrule
Shared feature
& 40 & 64 & 94 & 64 & 29 & 8 & 0 & 1 & 6 \\
Own DoM
& 34 & 52 & 87 & 79 & 35 & 10 & 0 & 3 & 6 \\
Crosscoder
& 52 & 62 & 82 & 75 & 22 & 7 & 0 & 0 & 6 \\
Written examples, own
& 11 & 60 & 83 & 105 & 33 & 8 & 0 & 0 & 6 \\
Random
& 194 & 40 & 24 & 26 & 12 & 4 & 0 & 0 & 2 \\
\bottomrule
\end{tabular}
\end{table}

\begin{table}[H]
\centering
\small
\caption{\textbf{Supervised steering transfer for every directed pair.}
Written-example directions are computed in the row model and applied to the column model through the shared frame.
Italic diagonal entries use the receiver's own direction.
Source means exclude the diagonal.}
\label{tab:app-written-pairs}
\setlength{\tabcolsep}{5pt}
\begin{tabular}{@{}lrrrrrrr@{}}
\toprule
Source / Receiver
& Qwen & Granite & OLMo & Ministral & Gemma & Apertus & Mean \\
\midrule
Qwen3.5 9B
& \textit{0.943} & 0.796 & 0.573 & 0.867 & 0.959 & 0.707 & 0.780 \\
Granite 4.1 8B
& 0.919 & \textit{0.876} & 0.593 & 0.879 & 0.971 & 0.693 & 0.811 \\
OLMo 3 7B
& 0.903 & 0.855 & \textit{0.591} & 0.847 & 0.955 & 0.729 & 0.858 \\
Ministral 3 8B
& 0.928 & 0.884 & 0.556 & \textit{0.881} & 0.949 & 0.723 & 0.808 \\
Gemma 4 12B
& 0.893 & 0.789 & 0.580 & 0.831 & \textit{0.973} & 0.641 & 0.747 \\
Apertus 8B
& 0.930 & 0.809 & 0.567 & 0.837 & 0.967 & \textit{0.692} & 0.822 \\
\bottomrule
\end{tabular}
\end{table}

\begin{table}[H]
\centering
\small
\caption{\textbf{Difference-of-means transfer through rotations
and fitted linear maps.}
Each off-diagonal cell reports \tool{} / ridge.
Italic diagonal entries are the receiver's own DoM score.
Mean transferred scores are 0.501 for \tool{} and 0.495 for ridge, compared with 0.483 for receiver-specific directions.}
\label{tab:app-dom-pairs}
\setlength{\tabcolsep}{4pt}
\begin{tabular}{@{}lcccccc@{}}
\toprule
Source / Receiver
& Qwen & Granite & OLMo & Ministral & Gemma & Apertus \\
\midrule
Qwen3.5 9B
& \textit{0.593} & 0.477 / 0.480 & 0.344 / 0.335
& 0.503 / 0.485 & 0.643 / 0.607 & 0.458 / 0.471 \\
Granite 4.1 8B
& 0.553 / 0.599 & \textit{0.427} & 0.289 / 0.341
& 0.499 / 0.508 & 0.616 / 0.643 & 0.445 / 0.450 \\
OLMo 3 7B
& 0.609 / 0.586 & 0.485 / 0.466 & \textit{0.342}
& 0.517 / 0.521 & 0.657 / 0.604 & 0.427 / 0.440 \\
Ministral 3 8B
& 0.589 / 0.570 & 0.477 / 0.467 & 0.347 / 0.330
& \textit{0.506} & 0.607 / 0.595 & 0.427 / 0.429 \\
Gemma 4 12B
& 0.609 / 0.620 & 0.490 / 0.459 & 0.320 / 0.337
& 0.540 / 0.513 & \textit{0.599} & 0.445 / 0.488 \\
Apertus 8B
& 0.636 / 0.622 & 0.479 / 0.453 & 0.357 / 0.347
& 0.544 / 0.493 & 0.638 / 0.605 & \textit{0.432} \\
\bottomrule
\end{tabular}
\end{table}

\subsubsection{Sparsity and pooling controls}
\label{app:steerwhy}

We compare the shared SAE direction with a decoder direction learned in the receiver alone and with difference-of-means directions averaged across models. Neither control matches the shared feature's steering score.

\begin{table}[H]
\centering
\small
\caption{\textbf{Sparse dictionary learning and pooling controls.}
``SAE-learned'' denotes a direction learned through sparse coding, not a vector with sparse residual coordinates.
Differences are paired over 300 feature--model combinations, intervals use the bootstrap procedure in
\autoref{tab:app-steering-paired}.}
\label{tab:app-steering-pooling}
\setlength{\tabcolsep}{5pt}
\begin{tabular}{@{}lccrr@{}}
\toprule
Direction
& SAE-learned
& \shortstack{Pooled across\\models}
& Score
& \shortstack{Shared feature minus\\this direction (95\% interval)} \\
\midrule
Shared SAE feature
& Yes & Yes & 0.579 & -- \\
Own-dictionary feature
& Yes & No & 0.498 & $0.081\ [0.048,\,0.115]$ \\
DoM averaged across six models
& No & Yes & 0.497 & $0.082\ [0.049,\,0.117]$ \\
Own DoM
& No & No & 0.483 & $0.096\ [0.062,\,0.128]$ \\
\bottomrule
\end{tabular}
\end{table}

The difference-of-means controls use passages selected by the shared feature's activations. Written-example directions provide a separate supervised comparison and score 0.826.
These results demonstrate the capability for transferring unsupervised steering directions across models.

\subsubsection{Example continuations}
\label{app:steerexamples}

All examples continue ``Our company was founded in 1987 and since then'' using shared SAE directions at the selected model-specific strengths. Excerpts are truncated to approximately 28 words and retain generated wording, including repetition and off-topic continuations.

\begin{table}[H]
\centering
\small
\caption{\textbf{Steering toward volcanic activity and
geological formations.}}
\label{tab:app-examples-volcanoes}
\setlength{\tabcolsep}{5pt}
\begin{tabular}{@{}lrp{0.73\linewidth}@{}}
\toprule
Model & Strength & Continuation \\
\midrule
Qwen3.5 9B & 8
& , we have grown to form a complex system of several volcanoes, including the active Dzhadek and Tsebel. The easternmost volcano in the complex, which has been erupting \\[4pt]

Granite 4.1 8B & 8
& has grown to the largest in its class in North America. It is the largest company in the world in its class. The company has a broad variety \\[4pt]

OLMo 3 7B & 6
& we have been expanding and have been recognized as a large scale and long lasting one. The company was initially formed from a large amount of faulted material \\[4pt]

Ministral 3 8B & 6
& , we have grown to become one of the most impressive and spectacular geological features in the world. Our volcanic eruptions have created a series of valleys, peaks, \\[4pt]

Gemma 4 12B & 6
& we have been operating within the area of the Ebro valley in the central part of the Iberian Peninsula. This is the region of the Spanish Pyrenees, where \\[4pt]

Apertus 8B & 4
& we have been developing and manufacturing our own products, making our own research and performing our own testing and analysis. Today, we are one of the most recognized \\
\bottomrule
\end{tabular}
\end{table}

\begin{table}[H]
\centering
\small
\caption{\textbf{Steering toward Linux command-line usage and file-management instructions.}}
\label{tab:app-examples-linux}
\setlength{\tabcolsep}{5pt}
\begin{tabular}{@{}lrp{0.73\linewidth}@{}}
\toprule
Model & Strength & Continuation \\
\midrule
Qwen3.5 9B & 4
& we have been building, testing and using the utility to create a custom program to convert a file from one format to another. This method will not work \\[4pt]

Granite 4.1 8B & 4
& we have been providing custom solutions to help you with your code. Our service is very easy to use, and we have a large selection of code examples \\[4pt]

OLMo 3 7B & 4
& we have developed a great number of different scripts for different purposes. One of the most common ones is to create a list of files that are stored \\[4pt]

Ministral 3 8B & 4
& we have created a number of programs, including an SQL editor and an SQL debugger. Our code was simple and very readable, but we decided to create a \\[4pt]

Gemma 4 12B & 4
& we have made several versions of the same script. First we made a simple script to create an email and then we used the same script to create \\[4pt]

Apertus 8B & 6
& we have been working with the following: - PHP - Java - Python - Angular - C\# Our main function is to create and run scripts, but also \\
\bottomrule
\end{tabular}
\end{table}

\subsection{Shared representation, private implementation}
\label{app:private}

\subsubsection{Bands}
\label{app:bands}

Let $h_t$ be the residual state at position $t$, and represent the $\bar h_{w(t)}$ the model's mean state for the current token, estimated on fitting documents. We remove token identity by forming $c_t=h_t-\bar h_{w(t)}$. Let $s_W(t)$ average $c$ over the preceding $W$ tokens, including position $t$.
We define five components:
\[
\begin{aligned}
b_1 &= c-s_2,\qquad
b_2 = s_2-s_4,\qquad
b_3 = s_4-s_{16},\\
b_4 &= s_{16}-s_{64},\qquad
b_5 = s_{64}.
\end{aligned}
\]
The components sum exactly to $c$. Their span labels describe the averaging scales rather than disjoint frequency intervals.

Cross-model agreement is the cosine between corresponding aligned components, averaged over positions and then model pairs. The other-document control compares components at the same position index in different documents. Seed comparisons use separate alignments fitted within each seed family.
Base models and their fine-tunes are compared directly, without fitting a map.

\begin{table}[H]
\centering
\small
\caption{\textbf{Cross-family agreement increases with context scale.}
The core comparison averages 30 directed pairs.
Seed results average five architecture-and-size groups containing 21 seeds; fine-tune results average thirteen base--fine-tune pairs.
Evaluation uses 60 held-out documents (59 for Pythia).
The other-document control uses 20 documents.}
\label{tab:app-bands}
\setlength{\tabcolsep}{6pt}
\begin{tabular}{@{}lrrrrr@{}}
\toprule
Comparison
& $<2$ tokens & 2--4 & 4--16 & 16--64 & $64+$ \\
\midrule
Different families, joint frame
& 0.41 & 0.45 & 0.53 & 0.59 & 0.77 \\
Different families, token-only frame
& 0.41 & 0.44 & 0.51 & 0.55 & 0.69 \\
Other-document control, joint frame
& 0.00 & 0.00 & 0.01 & 0.04 & 0.13 \\
Independent seeds, same architecture
& 0.59 & 0.63 & 0.69 & 0.71 & 0.83 \\
Base model and fine-tune, no map
& 0.90 & 0.91 & 0.92 & 0.90 & 0.95 \\
\bottomrule
\end{tabular}
\end{table}

\begin{table}[H]
\centering
\small
\caption{\textbf{Agreement by receiver in the joint frame.}
Each receiver averages its five source models.
The final row reports each band's variance relative to the context component's variance.}
\label{tab:app-bands-receiver}
\setlength{\tabcolsep}{6pt}
\begin{tabular}{@{}lrrrrr@{}}
\toprule
Receiver
& $<2$ tokens & 2--4 & 4--16 & 16--64 & $64+$ \\
\midrule
Qwen3.5 9B
& 0.45 & 0.49 & 0.58 & 0.64 & 0.81 \\
Granite 4.1 8B
& 0.45 & 0.49 & 0.55 & 0.59 & 0.76 \\
OLMo 3 7B
& 0.43 & 0.47 & 0.55 & 0.60 & 0.77 \\
Ministral 3 8B
& 0.44 & 0.48 & 0.57 & 0.62 & 0.78 \\
Gemma 4 12B
& 0.36 & 0.41 & 0.51 & 0.59 & 0.78 \\
Apertus 8B
& 0.34 & 0.36 & 0.44 & 0.52 & 0.73 \\
\midrule
Band/context variance ratio
& 0.32 & 0.20 & 0.24 & 0.10 & 0.18 \\
\bottomrule
\end{tabular}
\end{table}

\begin{table}[H]
\centering
\small
\caption{\textbf{Independent-seed agreement by architecture and size.}
Each row averages all ordered seed pairs within that group.
The final row weights the five groups equally.}
\label{tab:app-bands-seeds}
\setlength{\tabcolsep}{6pt}
\begin{tabular}{@{}lrrrrrr@{}}
\toprule
Seed group & Seeds
& $<2$ tokens & 2--4 & 4--16 & 16--64 & $64+$ \\
\midrule
Pythia 70M
& 4 & 0.57 & 0.62 & 0.67 & 0.69 & 0.80 \\
Pythia 160M
& 4 & 0.54 & 0.60 & 0.68 & 0.70 & 0.82 \\
Pythia 410M
& 3 & 0.53 & 0.58 & 0.66 & 0.69 & 0.81 \\
GPT-2 small, Stanford CRFM
& 5 & 0.64 & 0.68 & 0.73 & 0.77 & 0.90 \\
GPT-2 medium, Stanford CRFM
& 5 & 0.65 & 0.68 & 0.69 & 0.69 & 0.81 \\
\midrule
Mean & 21 & 0.59 & 0.63 & 0.69 & 0.71 & 0.83 \\
\bottomrule
\end{tabular}
\end{table}

\begin{table}[H]
\centering
\small
\caption{\textbf{Fine-tuning largely preserves the base model's band directions.}
Cosine at corresponding positions and the same mid-depth block, without alignment. Each pair is evaluated on 60 documents.}
\label{tab:app-bands-finetunes}
\setlength{\tabcolsep}{5pt}
\begin{tabular}{@{}llrrrrr@{}}
\toprule
Base model & Fine-tune
& $<2$ tokens & 2--4 & 4--16 & 16--64 & $64+$ \\
\midrule
Qwen3.5 2B & Instruct
& 0.92 & 0.93 & 0.94 & 0.91 & 0.96 \\
Qwen3.5 4B & Instruct
& 0.93 & 0.94 & 0.95 & 0.92 & 0.97 \\
Qwen3.5 9B & Instruct
& 0.95 & 0.95 & 0.96 & 0.93 & 0.98 \\
Granite 4.1 3B & Instruct
& 0.96 & 0.96 & 0.96 & 0.93 & 0.98 \\
Granite 4.1 8B & Instruct
& 0.96 & 0.96 & 0.96 & 0.93 & 0.97 \\
Ministral 3 3B & Instruct
& 0.92 & 0.92 & 0.93 & 0.91 & 0.96 \\
Ministral 3 8B & Instruct
& 0.94 & 0.94 & 0.95 & 0.93 & 0.97 \\
Ministral 3 8B & Reasoning
& 0.84 & 0.86 & 0.88 & 0.87 & 0.93 \\
Ministral 3 14B & Instruct
& 0.95 & 0.95 & 0.96 & 0.93 & 0.98 \\
Apertus 8B & Instruct
& 0.93 & 0.94 & 0.94 & 0.92 & 0.97 \\
OLMo 3 7B & Instruct-SFT
& 0.79 & 0.81 & 0.83 & 0.82 & 0.88 \\
OLMo 3 7B & Instruct
& 0.79 & 0.80 & 0.82 & 0.81 & 0.88 \\
OLMo 3 7B & Think
& 0.83 & 0.84 & 0.86 & 0.84 & 0.91 \\
\midrule
Mean of thirteen & 
& 0.90 & 0.91 & 0.92 & 0.90 & 0.95 \\
\bottomrule
\end{tabular}
\end{table}

\begin{table}[H]
\centering
\small
\caption{\textbf{Individual bands carry complementary information.}
The receiver retains its own token-identity state.
``Only'' adds one context band; ``all but'' adds every other band. Results average 30 directed pairs on 60 held-out documents. In this intervention, token identity alone recovers 0.50; adding the full translated context recovers 0.92. The receiver's full native state recovers 1.00.}
\label{tab:app-band-recovery}
\setlength{\tabcolsep}{6pt}
\begin{tabular}{@{}lrrrrr@{}}
\toprule
Context supplied
& $<2$ tokens & 2--4 & 4--16 & 16--64 & $64+$ \\
\midrule
Translated: only this band
& 0.72 & 0.69 & 0.70 & 0.57 & 0.60 \\
Translated: all but this band
& 0.89 & 0.90 & 0.89 & 0.90 & 0.88 \\
Receiver's own: only this band
& 0.79 & 0.74 & 0.74 & 0.57 & 0.62 \\
Receiver's own: all but this band
& 0.96 & 0.98 & 0.97 & 0.99 & 0.95 \\
\bottomrule
\end{tabular}
\end{table}

\subsubsection{Neurons}
\label{app:neurons}

A neuron with activation $a_j(t)$ and output vector $w_j$ writes $a_j(t)w_j$ into the residual stream.
For a shared feature with decoder direction $d_f$, we score a neuron's directional contribution on passage $p$ as
\[
C_{j,f}(p)
=
\bar a_j(p)\,
\langle \tilde w_j,d_f\rangle,
\]
where $\bar a_j(p)$ is its mean passage activation and $\tilde w_j$ is its write vector expressed through the linear read map into shared coordinates. This score measures its write along the decoder direction.

For each feature and model, we select the 100 neurons with the largest mean absolute contribution over 25{,}000 passage windows from 1{,}500 documents. Each selected source neuron is matched to the receiver neuron with the highest absolute
activation correlation, searching all MLP neurons up to the read block. The analysis includes 457 shared features with sufficient activations.

We report absolute activation correlation (``fire'') and write-direction cosine multiplied by the sign of that correlation (``write''). Values are aggregated by taking medians over selected neurons, then features, then the model pairs.
Half of the cross-family matches are negatively correlated, while none of the fine-tune matches are.

\begin{table}[H]
\centering
\small
\caption{\textbf{Shared features have different neuron implementations, even across seeds of the same architecture.}
Feature is shared-feature activation correlation; fire is matched-neuron activation correlation; write is signed write-direction cosine. Parentheses give ranges over model pairs, seed groups, or fine-tunes, rather than confidence intervals. Chance fire repeats the matching search after shuffling one model's passage order.}
\label{tab:app-neurons}
\setlength{\tabcolsep}{4pt}
\begin{tabular}{@{}llcccc@{}}
\toprule
Comparison & Pairs & Feature & Fire & Write & Chance fire \\
\midrule
Different families
& 30 directed
& 0.91
& 0.38 (0.32--0.47)
& 0.06 (0.04--0.11)
& 0.09 \\

Same-architecture seeds
& 70 directed
& 0.88 (0.84--0.93)
& 0.51 (0.47--0.56)
& 0.06 (0.03--0.15)
& 0.03 \\

Base model and fine-tune
& 13
& 0.96 (0.94--0.98)
& 0.97 (0.84--0.98)
& 1.00 (0.97--1.00)
& 0.08 \\
\bottomrule
\end{tabular}
\end{table}

\begin{table}[H]
\centering
\small
\caption{\textbf{Neuron comparisons within each seed group.}
Medians over all ordered pairs of seeds.
Each group uses its own frame and dictionary.
A randomly selected neuron pair has write cosine 0.00.}
\label{tab:app-neurons-seeds}
\setlength{\tabcolsep}{6pt}
\begin{tabular}{@{}lrrrrrr@{}}
\toprule
Seed group & Directed pairs & Features
& Feature & Fire & Write & Chance fire \\
\midrule
Pythia 70M
& 12 & 66  & 0.84 & 0.47 & 0.03 & 0.03 \\
Pythia 160M
& 12 & 194 & 0.88 & 0.50 & 0.05 & 0.03 \\
Pythia 410M
& 6  & 210 & 0.88 & 0.52 & 0.06 & 0.03 \\
GPT-2 small
& 20 & 210 & 0.93 & 0.56 & 0.15 & 0.03 \\
GPT-2 medium
& 20 & 225 & 0.92 & 0.51 & 0.07 & 0.03 \\
\bottomrule
\end{tabular}
\end{table}

\begin{table}[H]
\centering
\small
\caption{\textbf{Fine-tuning largely preserves neuron responses and write directions.}
Metrics follow \autoref{tab:app-neurons}.}
\label{tab:app-neurons-finetunes}
\setlength{\tabcolsep}{6pt}
\begin{tabular}{@{}llrrr@{}}
\toprule
Base model & Fine-tune & Feature & Fire & Write \\
\midrule
Qwen3.5 2B & Instruct
& 0.95 & 0.97 & 1.00 \\
Qwen3.5 4B & Instruct
& 0.96 & 0.98 & 1.00 \\
Qwen3.5 9B & Instruct
& 0.98 & 0.98 & 1.00 \\
Granite 4.1 3B & Instruct
& 0.96 & 0.98 & 1.00 \\
Granite 4.1 8B & Instruct
& 0.97 & 0.98 & 1.00 \\
Ministral 3 3B & Instruct
& 0.96 & 0.97 & 1.00 \\
Ministral 3 8B & Instruct
& 0.97 & 0.98 & 1.00 \\
Ministral 3 8B & Reasoning
& 0.95 & 0.92 & 0.98 \\
Ministral 3 14B & Instruct
& 0.98 & 0.98 & 1.00 \\
Apertus 8B & Instruct
& 0.97 & 0.97 & 1.00 \\
OLMo 3 7B & Instruct-SFT
& 0.94 & 0.84 & 0.97 \\
OLMo 3 7B & Instruct
& 0.94 & 0.84 & 0.97 \\
OLMo 3 7B & Think
& 0.95 & 0.87 & 0.97 \\
\bottomrule
\end{tabular}
\end{table}

As a matching-rule control, restricting candidates to the receiver's 300 highest-contributing neurons for the same feature gives cross-family fire correlation 0.26 and write cosine 0.04. Fine-tune comparisons give 0.97 and 1.00, respectively. This earlier control uses unsigned activation correlation.


\end{document}